\documentclass[10pt,twocolumn,letterpaper]{article}

\usepackage[pagenumbers]{cvpr} %
\usepackage{graphicx}
\usepackage{amsmath}
\usepackage{amssymb}
\usepackage{booktabs}
\usepackage{framed}
\usepackage[table]{xcolor}
\definecolor{rk1}{HTML}{F6A6A6}
\definecolor{rk2}{HTML}{FBCF9D}
\definecolor{rk3}{HTML}{F7EE9E}
\definecolor{rk4}{HTML}{BCE0BC}
\definecolor{rk5}{HTML}{B6D3F0}

\definecolor{posdelta}{HTML}{1A7F37}
\definecolor{negdelta}{HTML}{C1121F}
\definecolor{oursbg}{HTML}{E6F4EA}
\newcommand{\dpos}[1]{\textcolor{posdelta}{#1}}
\newcommand{\dneg}[1]{\textcolor{negdelta}{#1}}

\definecolor{cvprblue}{rgb}{0.21,0.49,0.74}
\usepackage[pagebackref,breaklinks,colorlinks,allcolors=cvprblue]{hyperref}

\title{Grounding 3D CT Report Generation with Citable Evidence}

\author{
Xinyuan Zheng$^{1,2}$ \quad
Chaowei Wu$^{1}$ \quad
Peiyu Duan$^{1,2}$ \quad
Yoshihisa Shinagawa$^{1}$ \quad
Sepehr Farhand$^{1}$ \\
Zhenyu Bu$^{1,3}$ \quad
Chushu Shen$^{1,4}$ \quad
Haoyan Ding$^{1,4}$ \quad
Gerardo Hermosillo Valadez$^{1}$ \quad
Xueqi Guo$^{1,*}$ \\[0.5em]
{\normalsize $^{1}$Siemens Medical Solutions USA, Inc. \quad $^{2}$Yale University} \\
{\normalsize $^{3}$The Ohio State University \quad $^{4}$University of California, Los Angeles} \\[0.3em]
{\tt\small xinyuan.zheng@yale.edu \quad xueqi.guo@siemens-healthineers.com}
}

\begin{document}
\maketitle
{\let\thefootnote\relax\footnotetext{\raggedright%
Work done during Xinyuan Zheng's internship at Siemens Medical Solutions USA, Inc. $^{*}$Corresponding author.}}
\begin{abstract}

Radiology reports, unlike general purpose texts, are strictly grounded in image evidence: each finding ties a named anatomical structure to a measured observation in the image. Current 3D CT report generators generally pass dense visual features to a language decoder, which can implicitly describe the image but cannot cite or trace back the supporting evidence from corresponding regions. We introduce a framework that turns a CT volume into citable evidence. Our approach generates reasoning traces by segmenting anatomy, detecting anomalies with an annotation-free diffusion model, and measuring each candidate region. Each region receives one index shared by its voxel mask, a pooled visual token and a line of measurements. On CT-RATE, with two frozen 3D encoders, it raises clinical macro-F1 from 0.060 to 0.479 and from 0.022 to 0.493, and improves performance on all 18 abnormalities. It matches the strongest generators' language quality while achieving better clinical performance, training only about 1\% of the decoder's parameters. Our approach further links each generated finding to its supporting region and measurement, so that readers can verify it against the scan.
\end{abstract}

\begin{figure}[t]
\centering
\includegraphics[width=\columnwidth]{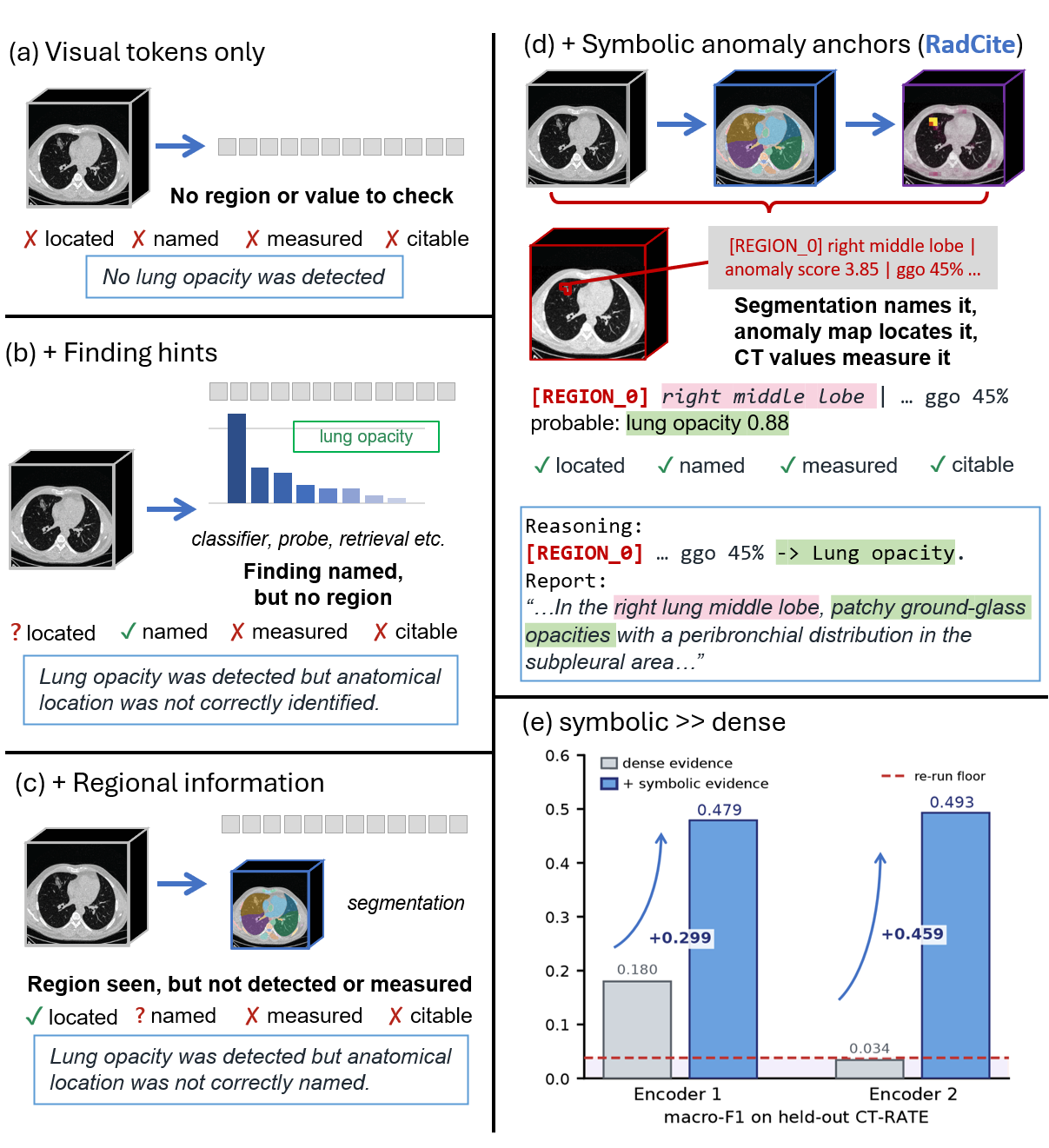}
\caption{\textbf{(a)} With visual tokens only, the decoder misses the finding. \textbf{(b)} Finding hints name the finding but not its location. \textbf{(c)} Regional information shows where to look, but the finding is neither detected nor measured. \textbf{(d)} Symbolic anomaly anchors link the region named by segmentation, the anomaly located by the anomaly map and its CT values. The decoder cites the anchor in its reasoning. \textbf{(e)} Symbolic evidence outperforms dense evidence on both encoders, raising macro-F1 well above the re-run floor.}
\label{fig:teaser}
\end{figure}    

\section{Introduction}
\label{sec:intro}
A radiology report is inherently citational. It is a set of clinical claims, each tied to a named structure and an observation. A radiologist who reviews and signs a generated report must be able to check each claim against the scan. This requires the model to actually look at and derive from the image. However, recent research has found that vision language models (VLMs) often answer from language priors rather than real visual evidence \cite{chen_are_2024,tong_eyes_2024}, under-use visual information that their encoders do capture \cite{fu_hidden_2025,liu_seeing_2025}, and may state that they re-examine the image without doing so \cite{shi_are_2026}. Report generation is particularly exposed, since a fluent generic report already scores well against the reference. 

This gap between plausible text and accurate reporting raises a second question about how to better evaluate the generated radiology reports. We observe in our experiment that an ungrounded decoder comes close to our model in language overlap metrics while recovering almost none of the abnormalities. We find that language-overlap metrics such as BLEU, ROUGE-L and CIDEr diverge from clinical correctness. Clinical F1 can improve when language-overlap scores declines, higher overlap scores can also accompany worse performance on clinical findings. We suggest evaluating medical VLMs primarily by clinical utility and report language overlap metrics as a complement.

To reduce such errors in reported clinical findings, visual grounding is commonly used in recent VLMs. Some recent 3D CT report generators pursue grounding by giving the decoder finer visual evidence \cite{hamamci_ct2rep_2024,hamamci_generalist_2026,shi_hsenet_2025,lai_e3d-gpt_2024}. These features can encode spatial and intensity information, but do not provide explicit identifiers linked to anatomical locations and quantitative measurements. %
We therefore propose to make the evidence explicit, complement visual features with named, quantified, and addressable evidence. We argue that evidence is most useful to a language decoder when it already has the form a report needs. 

We introduce \emph{RadCite}, a framework that mirrors the sequential workflow of radiological interpretation, making evidence named, quantified, and addressable (See Fig. \ref{fig:teaser}). 
RadCite thus takes evidence extraction and evidence-grounded reasoning as prerequisites for report generation. 
With its evidence channels, RadCite raises macro-F1 over the ungrounded decoder from $0.060$ to $0.479$ and from $0.022$ to $0.493$ on two different encoders. The method improves all 18 abnormalities, most strongly those with a direct quantitative correlate. RadCite is also data-efficient since the evidence is auto-derived and not learned from reports. Our contributions are as follows:

\begin{itemize}\itemsep1pt
\item We introduce \emph{evidence anchors}, a unit of grounding that gives each region one index shared by a pooled visual token, a measurement record and a citation. Anchors are derived automatically from CT scans and supply the decoder with quantified evidence to ground its report on.
\item We make generated reports \emph{traceable}: a grounded reasoning trace links each claim to the CT voxels that support it, so claims in the report can be followed back to the CT voxels that support it.
\item We propose \emph{RadCite}, a framework that makes evidence acquisition a mandatory stage of reporting, so that the decoder sees the image evidence. It trains about $1\%$ of a decoder, transfers across vision encoders, and improves all 18 abnormalities on CT-RATE.
\item We show that language metrics can conflict with clinical correctness through a systematic analysis of evidence channels, anomaly signal encodings and delivery routes. 
\end{itemize}

\section{Related Work}
\textbf{CT report generation.} CT-RATE \cite{hamamci_generalist_2026} provides a large-scale dataset of paired CT volumes and radiology reports and establishes the CT-CHAT baseline. CT2Rep \cite{hamamci_ct2rep_2024} introduced a 3D transformer encoder-decoder for report generation. Subsequent work has improved on encoding CT volumes through alternative encoder designs with stronger or dual encoders \cite{shi_hsenet_2025,lai_e3d-gpt_2024,shi_med-2e3_2025}, more efficient projectors \cite{bai_m3d_2024,xin_med3dvlm_2025}, BTB3D \cite{hamamci_better_2025} with finer volumetric tokenisers, and U-VLM \cite{shi_u-vlm_2026} with multi-layer feature injection. Alternatively, AdaRAG-CT \cite{liang_beyond_2026} retrieves reference text at generation time. Studies for relevant tasks include: fVLM \cite{shui_large-scale_2024} performs abnormality classification on CT-RATE. Merlin \cite{blankemeier_merlin_2026} generates abdominal reports. GenerateCT \cite{hamamci_generatect_2025}performs text-conditioned volume synthesis. In contrast to approaches that strengthen the visual pathway, our approach keeps the vision encoders frozen and changes what the decoder reads instead.

\textbf{Region-level grounding.} CT-GRAPH \cite{kalisch_ct-graph_2025} arranges organ-level visual features into an anatomical hierarchy, while CT-AGRG \cite{di_piazza_ct-agrg_2025} conditions a decoder on a label embedding. CT-Agent \cite{mao_ct-agent_2025} uses anatomy-specific tools in an agentic framework for CT question answering and report generation. In 2D, RGRG \cite{tanida_interactive_2023} detects anatomical regions and emits one sentence per region. In 3D, Reg2RG \cite{chen_large_2025} feeds an LLM visual features extracted inside anatomical masks and trains it on region-level reports. Unlike previous methods, RadCite links visual conditioning with anomaly-proposed
regions and measurements. Each region has an identifier shared by its voxel mask, visual token, measurement record, and generated citation, allowing findings to be traced back to the corresponding voxels. 

\textbf{Do VLMs see the image?} Evidence that it often does not is now broad, VLMs rely on the image less than their outputs suggest. VLMs might answer without the image \cite{chen_are_2024}, follow text over vision \cite{deng_words_2025}, miss simple visual details \cite{tong_eyes_2024,rahmanzadehgervi_vision_2024} and hallucinate objects \cite{li_evaluating_2023,guan_hallusionbench_2024,leng_mitigating_2024}, especially over long generations \cite{favero_multi-modal_2024}. Internally, visual attention fades after early layers \cite{chen_image_2025}, encoded information goes unused \cite{fu_hidden_2025,liu_seeing_2025}, and claimed re-inspection of the image need not occur \cite{shi_are_2026}. The same holds in medical imaging tasks \cite{jin_hidden_2024,yan_worse_2025,ramesh_improving_2022}. For 3D CT, abnormalities occupy a small fraction of the visual tokens, while normal statements dominate the reference, so a language prior alone already writes much of the report. RadCite addresses this problem by extracting region-level evidence before generation, and the decoder cites that evidence by region identifier in its structured reasoning trace. RadCite therefore makes the evidence explicit rather than solely relying on the model to attend to it.

\section{Methods}
\label{sec:design}

\begin{figure*}[t]
\centering
\includegraphics[width=\textwidth]{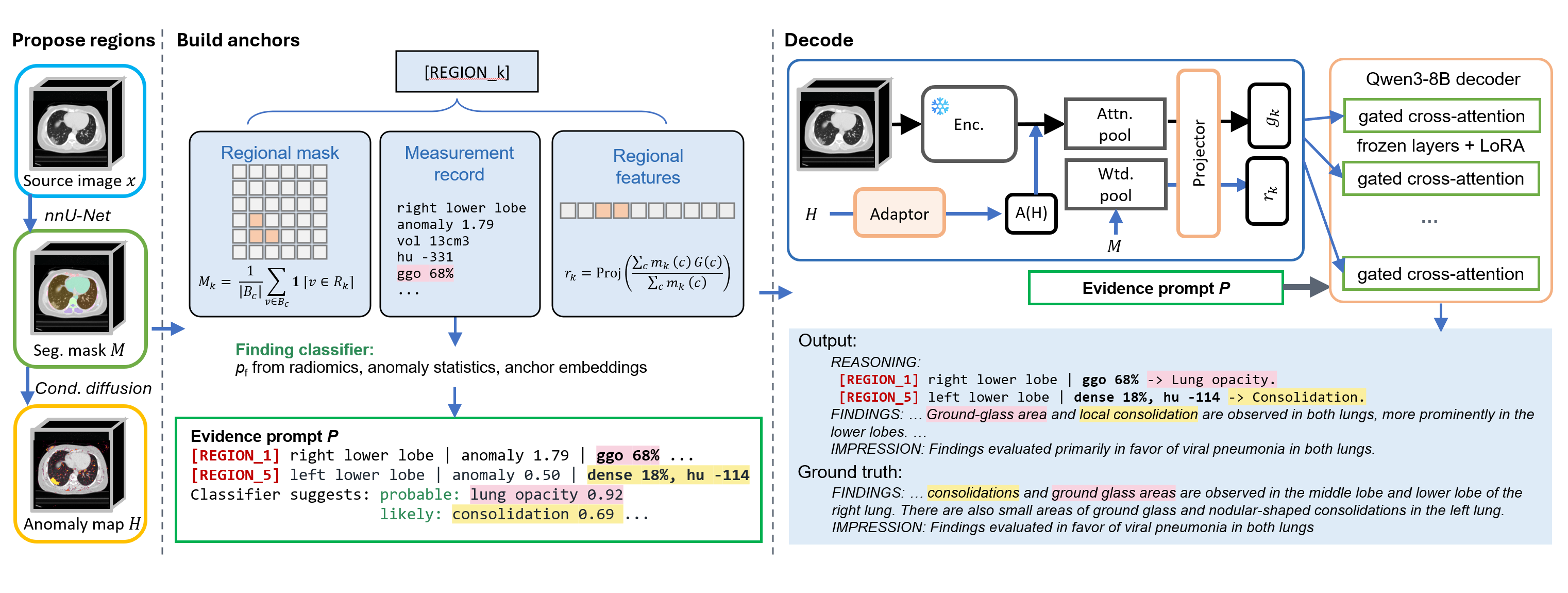}
\caption{\textbf{RadCite overview.} Segmentation and anomaly detection propose anatomical and anomaly-focused regions. For each proposed region, an anchor links a citation ID, a spatial mask and a measurement record. A heatmap adapter conditions the encoders and mask-weighted and attentional pooling produce regional and global visual tokens. }
\label{fig:method}
\end{figure*}

We build \emph{RadCite} as an evidence-grounded VLM following the radiologist workflow: look at the scan, localize what is suspicious, measure the physiological values, decide what each region shows, then write the report (See \cref{fig:method}). Anatomical segmentation and annotation-free anomaly detection propose candidate regions, quantitative CT measurements are taken inside them, an auxiliary classifier turns measurements into verdicts, and a decoder writes a grounded reasoning trace followed by the report. In parallel, a heatmap adapter incorporates dense anomaly information into the visual features supplied to the decoder, complementing the region-based evidence.

\subsection{Anomaly Signal}
\label{sec:chanA}
We segment every scan with TotalSegmentator \cite{wasserthal_totalsegmentator_2023} into anatomical structures, which name the regions and bound the measurements. Then we train a conditional diffusion model \cite{zheng_sac-diff_2026} for anomaly detection. The model conditions on those segmentations $M$ and produces an anomaly heatmap $H$. Simplex noise \cite{wyatt_anoddpm_2022} was used to improve sensitivity in detecting low-frequency anomalies. We train the anomaly detection model with healthy scans reported as free of findings, so it learns the distribution of normal anatomy. Given a query scan, it returns a pseudo-healthy reconstruction of it. We noise the query volume $x$ to a fixed intermediate timestep $t$, run the conditioned reverse process back, and take the squared difference between the query and its reconstruction as $H$:

\begin{equation}
\begin{aligned}
x_t &= \sqrt{\bar\alpha_t}\,x+\sqrt{1-\bar\alpha_t}\,\varepsilon,\quad \varepsilon\sim\mathcal{S},\\
\hat{x} &= \mathcal{R}_\theta(x_t\mid M),\qquad H=(x-\hat{x})^2,
\end{aligned}
\label{eq:ad}
\end{equation}
where $\mathcal{S}$ is multi-octave simplex noise, $\bar\alpha_t$ is the variance schedule and $\mathcal{R}_\theta$ is the learned reverse process. The approach is unsupervised and annotation-free.

As a result, $H$ is a region proposer that says where to look. Each proposal is one connected component of a thresholded $H$. Since reconstruction error is systematically larger in aerated lung than in mediastinal soft tissue, a single cut-off would spend the whole budget on lung, we therefore set the threshold per organ group at the $99$th percentile. Components are ranked by conspicuity $c(R)=\bar{H}(R)\,|R|^{1/3}$, their mean anomaly heat times their linear size, so that a single bright voxel cannot outrank a dim but real lesion. More details are given in Supp.~\cref{supp:ad}.

The anomaly evidence then reaches the decoder in a form it can read and cite: as anomaly statistics in each region's measurement record (\cref{sec:anchors}), as input features of the finding classifier (\cref{sec:clf}), and as the criterion that decides which region the reasoning trace cites for focal findings (\cref{sec:trace}). RadCite also incorporates dense anomaly information through a pooled 3D convolutional heatmap adapter, described in \cref{sec:method}. We compare alternative heatmap encodings in \cref{sec:dense}, where the pooled convolutional adapter design gains most consistently.

\begin{figure*}[t]
\centering
\includegraphics[width=\textwidth]{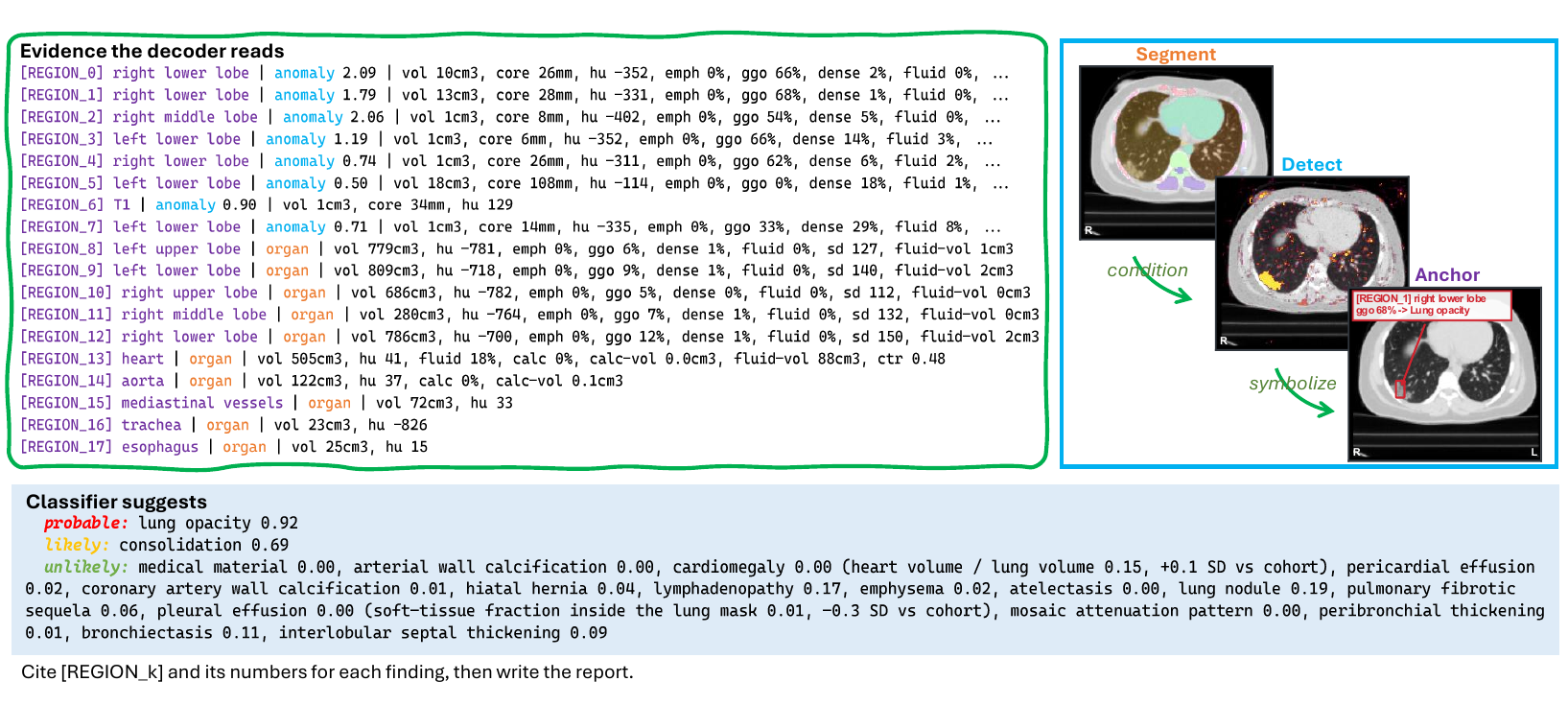}
\caption{\textbf{An example of what evidence the decoder reads.} A subject with
viral pneumonia is presented. The region list and calibrated classifier verdicts are shown. The red contour identifies the right lower lobe ground-glass citation.}
\label{fig:example}
\end{figure*}

\subsection{Region Anchors}
\label{sec:anchors}

Each proposal becomes an \emph{anchor}, our unit of grounding: a candidate 3D region together with everything measured inside it. An anchor plays three roles at once. It is a \emph{region}: the cells of the encoder's token grid that the region occupies, from which a visual feature is pooled. It is a \emph{record}: the quantities measured within the region, written into the prompt as checkable text. It is an \emph{address}: an identifier \texttt{[REGION\_k]} that a generated sentence can cite and that leads back to the region it names.

Anchors carry no human annotation and are derived automatically from segmentation and anomaly detection models. Each subject yields $K$ anchors, including anatomical regions and anomaly-proposed regions. Measurements include volume, Hounsfield Units (HU) distribution and anomaly statistics. The full list is given in Supp.~\cref{supp:anchors}. An example is shown in Fig. \ref{fig:teaser}.

Let $G\in\mathbb{R}^{24^3\times C}$ be the frozen feature grid and $m_k\in[0,1]^{24^3}$ the fractional occupancy of anchor $k$ over its cells. We pool a region token $r_k$ by averaging the grid features weighted by occupancy and mapping the result into the decoder's embedding space with the two-layer projector shared with the global visual tokens:
\begin{equation}
r_k=\mathrm{Proj}\!\left(\frac{\sum_{c}m_k(c)\,G(c)}{\sum_{c}m_k(c)}\right),
\label{eq:pool}
\end{equation}
yielding one token per named structure. The anchor's record is written into the prompt as a single line in a canonical measurement notation. \texttt{[REGION\_k]} thus addresses three representations of the same region: a pooled visual feature, a line of measurements, and the citation the model later emits. Through this shared address, every citation in the output points to a specific visual token and can be traced back to the image. \Cref{fig:teaser} shows one example for a subject, and \cref{fig:example} shows a complete prompt.

\subsection{Finding Classifier}
\label{sec:clf}
An independent 3-layer multi-label MLP produces a probability $p_f=\sigma\big(\mathrm{MLP}(\phi)\big)_f$ for each finding from a feature vector $\phi$ that concatenates radiomic summaries of the segmented structures, region occupancy, the region-level and global anomaly statistics, and principal components of the anchor region embeddings $z_{1:K}$. %
Every finding gets its operating threshold $\tau_f$ set so that its predicted positive rate matches its prevalence $\pi_f$, $\tau_f=Q_{1-\pi_f}(p_f)$, and the verdict is rendered into verbal bands defined relative to that threshold, so a finding with very low prevalence can still be called \emph{probable}. See Supp.~\cref{supp:clf} for classifier details.

\subsection{Reasoning Trace}
\label{sec:trace}
The three channels above change what the decoder reads, the following reasoning target changes what it is asked to write. We fine-tune the model to emit a \texttt{REASONING:} block whose steps each cite a \texttt{[REGION\_k]} and the specific number that licenses a finding. These traces are constructed rather than distilled from a teacher LLM, so a trace is not an invented rationale and cannot contain a plausible-sounding citation the imaging data does not support, which is the usual failure mode of distilled chain-of-thought. 

For a positive finding, a per-finding rule selects the anchor to cite. The anchor must lie in anatomy that can host the finding, focal findings prefer anomaly-proposed anchors, and candidates are ranked by the finding's own measurement. The step is then emitted as \texttt{[REGION\_k] anatomy | quantity (severity) -> Finding}. Support thresholds and HU bands follow standard quantitative-CT practice. The detailed rules are given in Supp.~\cref{supp:trace}. Since roughly one third of a CT report is explicit negation, negative steps such as \texttt{fluid-vol 4cm3 -> no pleural effusion} are included as well. The target forces the model to quote the quantity it was handed before concluding, which makes the evidence quotable rather than just present.

\subsection{RadCite}
\label{sec:method}
We propose RadCite, a grounded workflow that carries the designed evidence channels. Visual features enter through gated cross-attention, attending to the visual block. The evidence prompt $P$ contains the region measurement records and classifier verdicts. The visual context $V$ comprises global and regional visual features and incorporates dense anomaly information through a pooled convolutional heatmap adapter. This representation complements the region anchors, whose identifiers link the generated citations to their measurements and spatial locations.

The target $y$ consists of the reasoning trace followed by the radiologist's report. The report is decoded with the trace in context, so the cited evidence directly conditions the prose. With $P$ the evidence prompt and $V$ the visual block, supplied as cross-attention context, we minimize the next-token cross-entropy: 
\begin{equation}
\mathcal{L}(\theta) = -\sum_{t=1}^{|y|} \log p_\theta\!\left(y_t \,\middle|\, y_{<t},\, P,\, V\right).
\label{eq:loss}
\end{equation}
In this stage, we freeze both the encoder and detector and update only the adapter, the projector, LoRA parameters, and gated cross-attention blocks, about $1\%$ of the decoder's parameters.

\begin{figure*}[t]
\centering
\includegraphics[width=\textwidth]{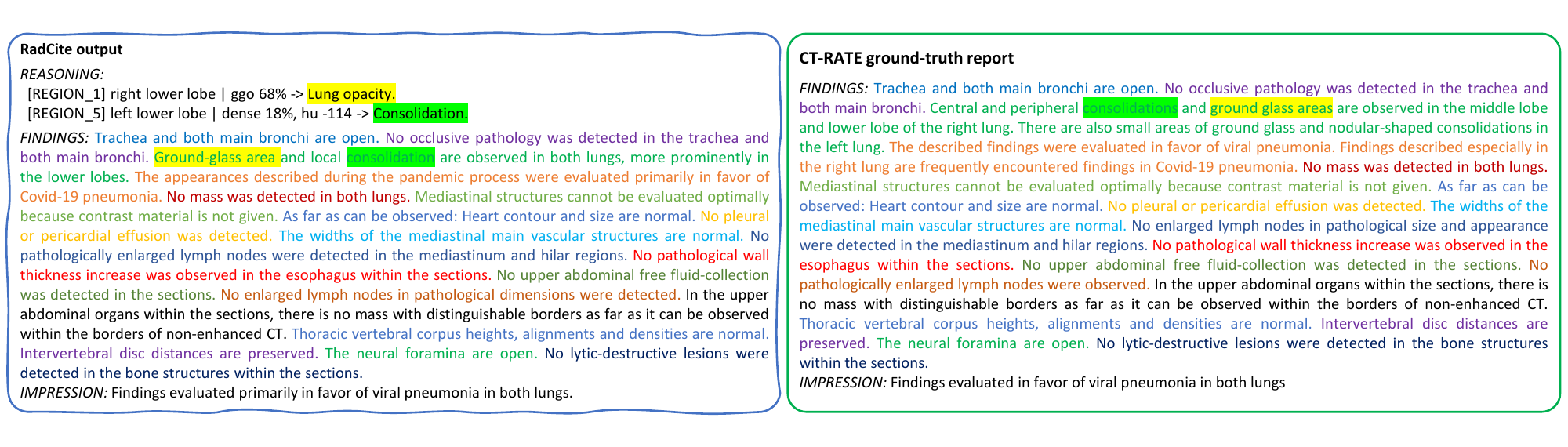}
\caption{\textbf{An example of a generated report.} For the same case with findings favoring viral pneumonia, the left panel shows RadCite's output and the right panel the corresponding ground-truth report. The generated reasoning trace cites right lower lobe ground-glass involvement and left lower lobe dense fraction, linking them to lung opacity and consolidation.}
\label{fig:case}
\end{figure*}

\section{Experiments}
\label{sec:experiments}

We evaluate RadCite on CT-RATE and analyze the contribution of each evidence channel on two encoders.

\textbf{Dataset and split.} We used the public dataset CT-RATE \cite{hamamci_generalist_2026}. Training uses 2{,}100 subjects drawn from the CT-RATE training split, and evaluation uses all 1{,}291 subjects of the held-out validation split. The anomaly detection diffusion model is trained using 500 healthy subjects from the CT-RATE training set. Subject selection and preprocessing details are described in Supp.~\cref{supp:data}.

\textbf{Encoders and Backbones.} We run all experiments on two publicly available frozen 3D CT encoders, referred to as Encoder~1 (CoLiPri \cite{wald_comprehensive_2026}) and Encoder~2 (CT-ViT \cite{hamamci_generatect_2025} from CT-CLIP \cite{hamamci_generalist_2026}) to show that RadCite is generalizable across different visual backbones. %
The decoder is Qwen3-8B \cite{yang_qwen3_2025}. We train LoRA adapters \cite{hu_lora_2021} of rank 16, $\alpha=32$. 

\textbf{Dense visual alternatives.}
\label{sec:dense} 
These representations preserve spatial information and encode the anomaly signal. An adapter then maps it into the decoder's embedding space. We investigate three injection strategies. (1) We directly inject the anomaly signal into the frozen feature grid through a parallel convolutional adapter: \texttt{G\_cond = G + zero\_conv(Conv3D(H))}. (2) We pool the anomaly signal onto the encoder's token grid through a dedicated adapter. (3) We represent the anomaly signal as 32 additional visual tokens.

\textbf{Implementation details.} 
The $K=18$ region tokens are inserted together with the textual region listing of \cref{fig:example}, so each visual region token has a textual counterpart the model can cite. The classifier verdict block of \cref{sec:clf} is appended, from an 18-finding classifier whose probabilities are isotonic-calibrated. The supervision target switches from the report alone to a grounded reasoning trace followed by the report. We use AdamW optimizer at a learning rate of $10^{-4}$. Gradient norm is clipped at $1.0$. The effective batch size is 8, and we fine-tune the models for 10 epochs. %
Gated cross-attention blocks with 8 heads and a hidden width of 128 are inserted every fourth decoder layer.

\textbf{Metrics.}\label{sec:metrics} We report clinical-efficacy metrics using the official CT-RATE RadBERT-RoBERTa-4m labeler: macro-F1, micro-F1, precision, recall and accuracy over 18 abnormalities, together with language metrics: BLEU-1, BLEU-4, ROUGE-L, CIDEr-D. As we found intrinstic conflict between the clinical metrics and language metrics, we choose clinical metrics as our primary readout (\cref{sec:lang}). Statistical significance is assessed with a subject-level paired bootstrap with 2{,}000 resamples.

\textbf{Baselines.} We compare with published report generators evaluated with the official labeler: CT2Rep \cite{hamamci_ct2rep_2024}, CT-CHAT 8B \cite{hamamci_generalist_2026}, CT-CHAT 70B \cite{hamamci_generalist_2026}, Merlin~\cite{blankemeier_merlin_2026}, BTB3D \cite{hamamci_better_2025}, Med-2E3~\cite{shi_med-2e3_2025}, M3D~\cite{bai_m3d_2024}, MS-VLM~\cite{lee_read_2026}, HSENet~\cite{shi_hsenet_2025}, U-VLM \cite{shi_u-vlm_2026}, AdaRAG-CT \cite{liang_beyond_2026} and CT-Agent \cite{mao_ct-agent_2025}. For component analysis, every configuration is compared with an otherwise identical one without the component under test. The ungrounded decoder with the same setting is the common reference.

\begin{table}[t]
\centering\scriptsize
\setlength{\tabcolsep}{2.5pt}
\renewcommand{\arraystretch}{1.12}
\resizebox{\columnwidth}{!}{\begin{tabular}{l rrr rrr}
\toprule
 & \multicolumn{3}{c}{clinical} & \multicolumn{3}{c}{language} \\
\cmidrule(lr){2-4}\cmidrule(lr){5-7}
system & macro-F1 & prec. & rec. & BLEU-1 & BLEU-4 & ROUGE-L \\
\midrule
CT2Rep~\cite{hamamci_ct2rep_2024}~/~\cite{hamamci_better_2025} & 0.160 & 0.435 & 0.128 & 0.372 & 0.213 & -- \\
Merlin~\cite{blankemeier_merlin_2026}~/~\cite{hamamci_better_2025} & 0.160 & 0.295 & 0.112 & 0.231 & 0.099 & -- \\
BTB3D-8~\cite{hamamci_better_2025} & 0.187 & 0.260 & 0.150 & 0.411 & 0.215 & -- \\
BTB3D-16~\cite{hamamci_better_2025} & 0.258 & 0.260 & 0.260 & 0.439 & 0.213 & -- \\
CT-CHAT 8B~\cite{hamamci_generalist_2026}~/~\cite{liang_beyond_2026} & 0.224 & 0.331 & 0.366 & 0.421 & 0.188 & 0.303 \\
CT-CHAT 70B~\cite{hamamci_generalist_2026}~/~\cite{liang_beyond_2026} & 0.161 & 0.334 & 0.131 & 0.356 & 0.182 & 0.321 \\
Med-2E3~\cite{shi_med-2e3_2025} & -- & -- & -- & 0.441 & -- & 0.389 \\
M3D~\cite{bai_m3d_2024}~/~\cite{mao_ct-agent_2025} & 0.148 & 0.407 & 0.009 & 0.435 & 0.245 & 0.400 \\
MS-VLM~\cite{lee_read_2026}~/~\cite{mao_ct-agent_2025} & 0.261 & 0.222 & 0.329 & -- & 0.232 & \underline{0.438} \\
HSENet~\cite{shi_hsenet_2025} & -- & -- & -- & \textbf{0.629} & 0.240 & 0.406 \\
U-VLM~\cite{shi_u-vlm_2026} & 0.414 & 0.491 & 0.429 & 0.474 & \underline{0.256} & -- \\
AdaRAG-CT 8B~\cite{liang_beyond_2026} & \underline{0.480} & 0.502 & 0.520 & 0.496 & 0.242 & 0.354 \\
AdaRAG-CT 70B~\cite{liang_beyond_2026} & 0.426 & 0.483 & 0.413 & 0.497 & 0.250 & 0.361 \\
CT-Agent~\cite{mao_ct-agent_2025} & 0.420 & 0.423 & 0.477 & 0.502 & 0.231 & \textbf{0.490} \\
\addlinespace[2pt]
\multicolumn{7}{l}{\textit{\textbf{this work}}}\\
\rowcolor{oursbg}\quad RadCite - Encoder1 & 0.479 & \textbf{0.550} & \underline{0.533} & \underline{0.508} & 0.250 & 0.373 \\
\rowcolor{oursbg}\quad RadCite - Encoder2 & \textbf{0.493} & \underline{0.519} & \textbf{0.573} & \underline{0.508} & \textbf{0.272} & 0.402 \\
\bottomrule
\end{tabular}
}
\caption{\textbf{Comparison with published report generators.} %
A second citation marks the study that reproduced the result. Bold and underline indicate the best and second-best.}
\label{tab:prior}
\end{table}

\subsection{Comparison with Existing Methods}
\label{sec:comparability}

\Cref{tab:prior} presents RadCite's performance compared with recently published CT-RATE report generators evaluated with the officially released RadBERT labeler. These baseline values are either reported in the original papers or reproduced by third parties. 

\textbf{RadCite delivers the strongest clinical efficacy.} With Encoder~2, RadCite reaches $0.493$ macro-F1, 0.519 precision and $0.573$ recall, and with Encoder~1 it attains $0.479$ macro-F1, $0.550$ precision and $0.533$ recall. Both variants combine high precision with high recall. The improvement comes from reporting more findings correctly rather than from moving along the precision-recall trade-off. RadCite improves macro-F1 using frozen vision encoders and lightweight adapters that train about $1\%$ of the decoder's parameters, while keeping each generated finding traceable to a cited region in the scan.

\begin{table}[t]
\centering\small
\setlength{\tabcolsep}{4pt}
\resizebox{\columnwidth}{!}{
\begin{tabular}{@{}cccc ccc ccc@{}}
\toprule
\multicolumn{4}{c}{Components}
& \multicolumn{3}{c}{Encoder 1}
& \multicolumn{3}{c}{Encoder 2} \\
\cmidrule(lr){1-4}
\cmidrule(lr){5-7}
\cmidrule(lr){8-10}
RA & CV & RT & HA
& macro-F1 & micro-F1 & acc.
& macro-F1 & micro-F1 & acc. \\
\midrule
-- & -- & -- & --
& 0.060 & 0.148 & 0.810
& 0.022 & 0.090 & 0.818 \\

-- & -- & -- & \checkmark
& 0.180 & 0.304 & 0.813
& 0.034 & 0.202 & 0.815 \\

\checkmark & -- & -- & --
& 0.219 & 0.297 & 0.813
& 0.118 & 0.198 & 0.826 \\

\checkmark & \checkmark & -- & --
& 0.315 & 0.414 & 0.822
& 0.298 & 0.373 & \textbf{0.835} \\

\checkmark & \checkmark & -- & \checkmark
& 0.320 & 0.418 & \textbf{0.838}
& 0.354 & 0.484 & 0.827 \\

\checkmark & \checkmark & \checkmark & --
& \underline{0.465} & \underline{0.524} & \underline{0.828}
& \underline{0.459} & \underline{0.521} & \underline{0.834} \\

\rowcolor{oursbg}
\checkmark & \checkmark & \checkmark & \checkmark
& \textbf{0.479} & \textbf{0.541} & \textbf{0.838}
& \textbf{0.493} & \textbf{0.545} & 0.828 \\
\bottomrule
\end{tabular}

}
\caption{
\textbf{Building RadCite channel by channel with two frozen encoders.}
Each row reports the clinical performance of a configuration.
RA: region anchors; CV: classifier verdict; RT: reasoning target;
HA: heatmap adapter.
}
\label{tab:overview}
\end{table}

\begin{table*}[t]
\centering\footnotesize
\setlength{\tabcolsep}{3.5pt}
\renewcommand{\arraystretch}{1.21}
\resizebox{\textwidth}{!}{

\begin{tabular}{@{}ll*{8}{c}@{}}
\toprule
& & \multicolumn{5}{c}{Clinical}
  & \multicolumn{3}{c}{Language} \\
\cmidrule(lr){3-7}
\cmidrule(lr){8-10}
Component added &  
& $\Delta$macro-F1 & $\Delta$micro-F1
& $\Delta$prec. & $\Delta$rec. & $\Delta$acc.
& $\Delta$BLEU-4 & $\Delta$ROUGE-L & $\Delta$CIDEr-D \\
\midrule

\multicolumn{10}{@{}l}{\textit{Symbolic evidence}} \\

RA & on $\emptyset$
& \dpos{+0.159}\textsuperscript{*} / \dpos{+0.096}\textsuperscript{*}
& \dpos{+0.148}\textsuperscript{*} / \dpos{+0.109}\textsuperscript{*}
& \dpos{+0.075}\textsuperscript{*} / \dpos{+0.130}\textsuperscript{*}
& \dpos{+0.127}\textsuperscript{*} / \dpos{+0.070}\textsuperscript{*}
& \dpos{+0.003} / \dpos{+0.008}\textsuperscript{*}
& \dpos{+0.012}\textsuperscript{*} / \dpos{+0.030}\textsuperscript{*}
& \dneg{-0.002} / \dpos{+0.036}\textsuperscript{*}
& \dneg{-0.017} / \dpos{+0.063} \\

CV & on $\emptyset$
& \dpos{+0.255}\textsuperscript{*} / \dpos{+0.266}\textsuperscript{*}
& \dpos{+0.273}\textsuperscript{*} / \dpos{+0.310}\textsuperscript{*}
& \dpos{+0.212}\textsuperscript{*} / \dpos{+0.169}\textsuperscript{*}
& \dpos{+0.234}\textsuperscript{*} / \dpos{+0.247}\textsuperscript{*}
& \dpos{+0.029}\textsuperscript{*} / \dpos{+0.022}\textsuperscript{*}
& \dpos{+0.016}\textsuperscript{*} / \dpos{+0.023}\textsuperscript{*}
& \dneg{-0.007} / \dpos{+0.009}
& \dpos{+0.038} / \dneg{-0.011} \\

CV & on RA
& \dpos{+0.096}\textsuperscript{*} / \dpos{+0.180}\textsuperscript{*}
& \dpos{+0.117}\textsuperscript{*} / \dpos{+0.174}\textsuperscript{*}
& \dpos{+0.048}\textsuperscript{*} / \dpos{+0.018}
& \dpos{+0.131}\textsuperscript{*} / \dpos{+0.152}\textsuperscript{*}
& \dpos{+0.009}\textsuperscript{*} / \dpos{+0.009}\textsuperscript{*}
& \dpos{+0.011}\textsuperscript{*} / \dpos{+0.011}\textsuperscript{*}
& \dneg{-0.013}\textsuperscript{*} / \dpos{+0.002}
& \dneg{-0.048}\textsuperscript{*} / \dneg{-0.048} \\

RT & on RA
& \dpos{+0.224}\textsuperscript{*} / \dpos{+0.257}\textsuperscript{*}
& \dpos{+0.218}\textsuperscript{*} / \dpos{+0.248}\textsuperscript{*}
& \dpos{+0.058}\textsuperscript{*} / \dneg{-0.158}\textsuperscript{*}
& \dpos{+0.293}\textsuperscript{*} / \dpos{+0.365}\textsuperscript{*}
& \dpos{+0.013}\textsuperscript{*} / \dneg{-0.042}\textsuperscript{*}
& \dpos{+0.004} / \dneg{-0.013}
& \dneg{-0.035}\textsuperscript{*} / \dneg{-0.056}\textsuperscript{*}
& \dneg{-0.074}\textsuperscript{*} / \dneg{-0.235}\textsuperscript{*} \\

RT & on RA+CV
& \dpos{+0.150}\textsuperscript{*} / \dpos{+0.161}\textsuperscript{*}
& \dpos{+0.110}\textsuperscript{*} / \dpos{+0.148}\textsuperscript{*}
& \dpos{+0.014} / \dneg{-0.047}\textsuperscript{*}
& \dpos{+0.177}\textsuperscript{*} / \dpos{+0.228}\textsuperscript{*}
& \dpos{+0.006}\textsuperscript{*} / \dneg{-0.001}\textsuperscript{*}
& \dpos{+0.022}\textsuperscript{*} / \dneg{-0.035}
& \dpos{+0.018}\textsuperscript{*} / \dneg{-0.045}\textsuperscript{*}
& \dpos{+0.037} / \dneg{-0.150} \\

\midrule
\multicolumn{10}{@{}l}{\textit{Dense anomaly encodings}} \\

Conv. adapter & on $\emptyset$
& \dneg{-0.060}\textsuperscript{*} / \dneg{-0.001}
& \dneg{-0.148}\textsuperscript{*} / \dneg{-0.009}
& \dneg{-0.241} / \dpos{+0.012}
& \dneg{-0.092}\textsuperscript{*} / \dneg{-0.006}
& \dpos{+0.010}\textsuperscript{*} / \dpos{+0.001}
& \dpos{+0.003} / \dpos{+0.003}
& \dpos{+0.026}\textsuperscript{*} / \dpos{+0.004}
& \dpos{+0.110}\textsuperscript{*} / \dpos{+0.007} \\

Conv. adapter & on RA
& \dpos{+0.065}\textsuperscript{*} / \dpos{+0.041}\textsuperscript{*}
& \dpos{+0.090}\textsuperscript{*} / \dpos{+0.065}\textsuperscript{*}
& \dpos{+0.006} / \dneg{-0.133}\textsuperscript{*}
& \dpos{+0.111}\textsuperscript{*} / \dpos{+0.069}\textsuperscript{*}
& \dneg{-0.002} / \dneg{-0.015}\textsuperscript{*}
& \dneg{-0.011} / \dneg{-0.019}\textsuperscript{*}
& \dneg{-0.047}\textsuperscript{*} / \dneg{-0.062}\textsuperscript{*}
& \dneg{-0.087}\textsuperscript{*} / \dneg{-0.109}\textsuperscript{*} \\

Pooled adapter & on $\emptyset$
& \dpos{+0.120}\textsuperscript{*} / \dpos{+0.012}\textsuperscript{*}
& \dpos{+0.155}\textsuperscript{*} / \dpos{+0.113}\textsuperscript{*}
& \dpos{+0.073}\textsuperscript{*} / \dpos{+0.008}
& \dpos{+0.135}\textsuperscript{*} / \dpos{+0.081}\textsuperscript{*}
& \dpos{+0.002} / \dneg{-0.003}\textsuperscript{*}
& \dneg{-0.004} / \dpos{+0.004}
& \dneg{-0.029}\textsuperscript{*} / \dneg{-0.047}\textsuperscript{*}
& \dneg{-0.002} / \dneg{-0.182}\textsuperscript{*} \\

Pooled adapter & on RA
& \dpos{+0.064}\textsuperscript{*} / \dpos{+0.034}\textsuperscript{*}
& \dpos{+0.116}\textsuperscript{*} / \dpos{+0.026}\textsuperscript{*}
& \dpos{+0.047}\textsuperscript{*} / \dneg{-0.221}\textsuperscript{*}
& \dpos{+0.129}\textsuperscript{*} / \dpos{+0.045}\textsuperscript{*}
& \dpos{+0.009}\textsuperscript{*} / \dneg{-0.031}\textsuperscript{*}
& \dneg{-0.053}\textsuperscript{*} / \dneg{-0.034}\textsuperscript{*}
& \dneg{-0.058}\textsuperscript{*} / \dneg{-0.067}\textsuperscript{*}
& \dneg{-0.116}\textsuperscript{*} / \dneg{-0.132}\textsuperscript{*} \\

Heatmap tokens & on $\emptyset$
& \dneg{-0.026}\textsuperscript{*} / \dneg{-0.019}\textsuperscript{*}
& \dpos{+0.064}\textsuperscript{*} / \dneg{-0.084}\textsuperscript{*}
& \dpos{+0.064}\textsuperscript{*} / \dneg{-0.167}\textsuperscript{*}
& \dpos{+0.047}\textsuperscript{*} / \dneg{-0.047}\textsuperscript{*}
& \dpos{+0.004}\textsuperscript{*} / \dpos{+0.002}
& \dneg{-0.007} / \dpos{+0.005}
& \dneg{-0.045}\textsuperscript{*} / \dpos{+0.031}\textsuperscript{*}
& \dneg{-0.076}\textsuperscript{*} / \dpos{+0.084}\textsuperscript{*} \\

Heatmap tokens &on RA
& \dneg{-0.068}\textsuperscript{*} / \dpos{+0.045}\textsuperscript{*}
& \dneg{-0.031}\textsuperscript{*} / \dpos{+0.048}\textsuperscript{*}
& \dpos{+0.054}\textsuperscript{*} / \dneg{-0.017}
& \dneg{-0.040}\textsuperscript{*} / \dpos{+0.039}\textsuperscript{*}
& \dpos{+0.009}\textsuperscript{*} / \dpos{0.000}
& \dneg{-0.018}\textsuperscript{*} / \dneg{-0.007}\textsuperscript{*}
& \dpos{+0.007} / \dpos{0.000}
& \dneg{-0.068}\textsuperscript{*} / \dneg{-0.005} \\

\bottomrule
\end{tabular}}
\caption{Component contributions under different starting configurations. Each metric cell reports the resulting changes as \textbf{Encoder 1 / Encoder 2}.
$\emptyset$ denotes the ungrounded model. RA: region anchors; CV: classifier verdict; RT: reasoning target; HA: heatmap adapter. Green and red indicate positive and negative changes. \textsuperscript{*} indicates statistical significance.}
\label{tab:labeler_ext}
\end{table*}

\subsection{Evidence Integration}
\label{sec:main}

\Cref{tab:overview} builds RadCite by adding one evidence channel at a time to an ungrounded decoder. The reasoning trace target provides the largest single gain. The evidence channels together reach $0.479$ / $0.541$ on Encoder~1 and $0.493$ / $0.545$ on Encoder~2. These macro-F1 scores are approximately $8\times$ and $22\times$ those of the ungrounded baselines. 

\textbf{Region anchors are the foundation of grounding.} Anchors alone raise macro-F1 by $+0.159$ and $+0.096$ and micro-F1 by $+0.148$ and $+0.109$, improving both precision ($+0.075$, $+0.130$) and recall ($+0.127$, $+0.070$). From the same starting point they are more effective than dense evidence, reaching $0.219$ and $0.118$ macro-F1 against $0.180$ and $0.034$ for the anomaly heatmap alone. Unlike an anomaly heatmap, an anchor tells the decoder which structure it is looking at and what was measured there. It also improves BLEU-4 on both encoders ($+0.012$, $+0.030$). Anchors further provide the addresses that the reasoning trace cites, enabling the largest gain in the model.

\textbf{The reasoning trace turns evidence into decisions.} Training the decoder to cite a region and its measurement before concluding is the strongest single component. On top of region anchors, it adds $+0.224$ and $+0.257$ macro-F1 and $+0.218$ and $+0.248$ micro-F1, and on top of anchors, with the classifier verdict it still adds $+0.150$ and $+0.161$ macro-F1. We found that the gain is driven by recall ($+0.293$ and $+0.365$ on region anchors), since each step must check a finding against a cited quantity, the decoder reports abnormalities that a decoder trained on reports alone leaves unmentioned. As the trace is constructed from the measurements rather than distilled from a teacher model, this gain comes with a verifiable rationale for every finding.

\textbf{The classifier verdict supplies a calibrated judgement.} Anchors report what was measured, and the verdict states what it likely means. On top of region anchors, this short text block adds $+0.096$ and $+0.180$ macro-F1 and $+0.117$ and $+0.174$ micro-F1 for the two encoders respectively. The decoder receives an explicit decision for every finding at the cost of a few dozen tokens.

\textbf{The heatmap adapter provides complementary information.} 
The adaptor improves macro-F1 across all three evaluated configurations on both encoders: by $+0.120$ / $+0.012$ on the ungrounded baseline, $+0.005$ / $+0.056$ with region anchors and classifier verdicts, and $+0.014$ / $+0.034$ when reasoning-target supervision is also included. The anomaly heatmap adapter complements these components.

\textbf{Grounding is encoder-agnostic.} Despite differences in their baseline performances, both encoders achieve similar clinical efficacy with the full RadCite. Encoder~2, the weaker encoder without grounding, ends with the slightly higher macro-F1 ($0.493$ \vs $0.479$). Report quality is therefore driven by the evidence the decoder receives, which makes RadCite directly transferable across visual backbones as stronger CT encoders become available. The gain from grounding is large where the visual representation is weak. 

\begin{table*}[t]
\centering\scriptsize
\setlength{\tabcolsep}{3.5pt}
\resizebox{\textwidth}{!}{\begin{tabular}{l*{8}{rr}}
\toprule
& \multicolumn{10}{c}{clinical} & \multicolumn{6}{c}{language} \\
\cmidrule(lr){2-11}\cmidrule(lr){12-17}
configuration
& macro-F1 & $\Delta$ & micro-F1 & $\Delta$ & prec. & $\Delta$ & rec. & $\Delta$ & acc. & $\Delta$
& BLEU-4 & $\Delta$ & ROUGE-L & $\Delta$ & CIDEr-D & $\Delta$ \\
\midrule
\multicolumn{17}{l}{{Encoder 1}}\\[1pt]
\addlinespace[2pt]
\textit{Prefix delivery} & 0.454 & -- & 0.538 & -- & 0.543 & -- & 0.533 & -- & 0.836 & -- & 0.239 & -- & 0.364 & -- & 0.094 & -- \\
\textit{Cross-attention delivery} & 0.479 & \dpos{+0.025}\textsuperscript{*} & 0.541 & \dpos{+0.003} & 0.550 & \dpos{+0.007} & 0.533 & \dneg{-0.001} & 0.838 & \dpos{+0.002} & 0.250 & \dpos{+0.012}\textsuperscript{*} & 0.373 & \dpos{+0.010} & 0.254 & \dpos{+0.161}\textsuperscript{*} \\
\addlinespace[3pt]
\midrule
\multicolumn{17}{l}{{Encoder 2}}\\[1pt]
\addlinespace[2pt]
\textit{Prefix delivery} & 0.489 & -- & 0.549 & -- & 0.535 & -- & 0.563 & -- & 0.834 & -- & 0.252 & -- & 0.370 & -- & 0.222 & -- \\
\textit{Cross-attention delivery} & 0.493 & \dpos{+0.005} & 0.545 & \dneg{-0.004}\textsuperscript{*} & 0.519 & \dneg{-0.016}\textsuperscript{*} & 0.573 & \dpos{+0.010}\textsuperscript{*} & 0.828 & \dneg{-0.006}\textsuperscript{*} & 0.272 & \dpos{+0.020}\textsuperscript{*} & 0.402 & \dpos{+0.031} & 0.218 & \dneg{-0.004} \\
\bottomrule
\end{tabular}
}
\caption{\textbf{Prefix \vs cross-attention delivery of the RadCite model.} Same configurations as \cref{tab:labeler_ext}.}
\label{tab:results_summary}
\end{table*}

\subsection{Ablation Study}
\label{sec:ablation}

\Cref{tab:labeler_ext} further isolates the effect of each component in several starting contexts. An asterisk marks significant differences ($p<0.05$, paired bootstrap).

\textbf{Symbolic channels.} Every symbolic contrast improves macro-F1 and micro-F1 on both encoders, in every starting context. On the ungrounded decoder, region anchors add $+0.159$ / $+0.096$ macro-F1 and the classifier verdict $+0.255$ / $+0.266$. On region anchors, the reasoning target adds $+0.224$ / $+0.257$. Anchors and the verdict improve precision and recall alike, since findings are tied to measured structures and to an explicit calibrated decision. The reasoning target acts mainly through recall, as checking each finding against a cited quantity surfaces abnormalities an unconstrained decoder omits. Anchors and the verdict also raise the BLEU-4 significantly on both encoders.

\textbf{Anomaly heatmap encoding.} Heatmap encodings that keep the anomaly signal aligned with the encoder's spatial grid are beneficial. The pooled convolutional adaptor improves macro-F1 and micro-F1 on both encoders. It alone raises micro-F1 of the ungrounded decoder by $+0.155$ and $+0.113$. On top of region anchors, the pooled convolutional adaptor yields $+0.064$ and $+0.034$, significant on both encoders. Using visual tokens to represent the heatmap yields less consistent improvements across the two encoders.

\textbf{Delivery route.} \Cref{tab:results_summary} compares prefix and cross-attention delivery of the visual block for the full model. Cross-attention improves macro-F1 ($+0.025$ and $+0.005$) and BLEU-4 ($+0.012$ and $+0.020$) on both encoders. Routing visual features through gated cross-attention leaves the prompt to the symbolic evidence and keeps the frozen decoder close to its pretrained function.

\subsection{Clinical Metrics vs. Language Metrics}
\label{sec:lang}

\textbf{Language overlap does not imply clinical correctness.} Across published systems, higher ROUGE-L does not imply higher macro-F1. The same divergence appears in our controlled comparisons. Adding the reasoning target to region anchors raises macro-F1 by $+0.224$ and $+0.257$ on the two encoders, yet lowers ROUGE-L ($-0.035$ / $-0.056$) and CIDEr-D ($-0.074$ / $-0.235$). Conversely, components that remove clinical content can raise overlap: on Encoder~1, the convolutional heatmap adapter on the ungrounded decoder reduces macro-F1 to $0.000$ while increasing ROUGE-L by $+0.026$ and CIDEr-D by $+0.110$, and on Encoder~2 the heatmap tokens lower macro-F1 while increasing ROUGE-L by $+0.031$ and CIDEr-D by $+0.084$. The ungrounded decoder itself reaches a ROUGE-L of $0.378$ and $0.376$, comparable to RadCite ($0.373$, $0.402$), at a macro-F1 of only $0.060$ and $0.022$.

\textbf{Why the metrics conflict.} A large part of a chest CT report consists of routine normal statements. A generic normal report shares many n-grams with the reference while missing its abnormalities and bering rewarded by language metrics. A report that states the findings actually present, often in wording that differs from the reference, is penalised even when it is clinically correct. Additionally, language metrics can even reward hallucination. Some ground truth reports describe interval change relative to a prior examination, \eg \emph{``It was also observed in the previous examination and no significant change was detected.''} Such an issue appears in $>$ 4\% of the reference reports, yet the model receives a single scan. We therefore treat clinical efficacy as the primary measure of report quality. 

\subsection{Per-Finding Analysis}
RadCite reaches F1 $>0.5$ on $8$ for Encoder 1 and $7$ for Encoder 2 of the 18 findings. The strongest results arise where anchors capture the finding directly. Arterial wall calcification ($0.756$ / $0.768$) and coronary artery wall calcification ($0.730$ / $0.740$) are cited with the calcified volume, i.e. voxels $\ge130$\,HU of the aorta and heart anchors, pleural effusion ($0.745$ / $0.722$) with the fluid-density volume in the lung anchors, and cardiomegaly ($0.654$ / $0.567$) with the cardiothoracic ratio. Measured evidence also benefits less frequent findings: pleural effusion with a prevalence of $0.093$ and cardiomegaly with a prevalence of $0.096$ are among the best detected abnormalities.

\subsection{Traceability to CT Scans}
Each anchor index is shared by a measurement line, a pooled visual token and a voxel mask, so a citation in the reasoning trace resolves to the exact image features and voxels behind a finding. \Cref{fig:example,fig:case} illustrate this for a subject with viral pneumonia. The trace cites right lower lobe ground-glass involvement and the dense fraction of the left lung, with its region index and measured value, and links them to lung opacity and consolidation before the report is written. Following the cited index back leads to the region contour in \cref{fig:example}, and the generated findings agree with the reference report. 
By design, the cited region must exist and the quoted value must match its measurement record.
Every claim can thus be checked against the CT scan.%

In deployment, a generated report serves as a draft that the radiologist reviews before sign-off. Since each statement in a RadCite draft has its supporting region and measurements attached, a finding can be confirmed by inspecting the cited region rather than re-reading the whole volume. Citable evidence thereby turns the draft into a clinically practical starting point.

\begin{table}[t]
\centering\scriptsize
\setlength{\tabcolsep}{2.5pt}
\renewcommand{\arraystretch}{1.2}
\begin{tabular}{>{\raggedright\arraybackslash}p{3.55cm} rrr rrr}
\toprule
 & \multicolumn{3}{c}{Encoder~1} & \multicolumn{3}{c}{Encoder~2} \\
\cmidrule(lr){2-4}\cmidrule(lr){5-7}
finding & F1 & prec. & rec. & F1 & prec. & rec. \\
\midrule
Lung nodule & 0.505 & 0.614 & 0.428 & 0.569 & 0.573 & 0.565 \\
Lung opacity & 0.730 & 0.699 & 0.765 & 0.673 & 0.653 & 0.694 \\
Pulmonary fibrotic sequela & 0.391 & 0.472 & 0.333 & 0.474 & 0.422 & 0.541 \\
Arterial wall calcification & 0.756 & 0.732 & 0.783 & 0.768 & 0.707 & 0.842 \\
Lymphadenopathy & 0.486 & 0.424 & 0.568 & 0.471 & 0.418 & 0.540 \\
Coronary artery wall calcification & 0.730 & 0.654 & 0.825 & 0.740 & 0.644 & 0.871 \\
Atelectasis & 0.510 & 0.455 & 0.579 & 0.467 & 0.496 & 0.441 \\
Emphysema & 0.444 & 0.451 & 0.438 & 0.425 & 0.470 & 0.388 \\
Consolidation & 0.525 & 0.516 & 0.535 & 0.616 & 0.516 & 0.765 \\
Hiatal hernia & 0.390 & 0.453 & 0.343 & 0.400 & 0.443 & 0.365 \\
Bronchiectasis & 0.297 & 0.287 & 0.308 & 0.300 & 0.246 & 0.383 \\
Peribronchial thickening & 0.312 & 0.305 & 0.320 & 0.284 & 0.250 & 0.328 \\
Cardiomegaly & 0.654 & 0.613 & 0.702 & 0.567 & 0.740 & 0.460 \\
Pleural effusion & 0.745 & 0.820 & 0.683 & 0.722 & 0.719 & 0.725 \\
Mosaic attenuation pattern & 0.256 & 0.348 & 0.202 & 0.360 & 0.392 & 0.333 \\
Medical material & 0.488 & 0.618 & 0.404 & 0.473 & 0.551 & 0.413 \\
Interlobular septal thickening & 0.288 & 0.350 & 0.244 & 0.332 & 0.299 & 0.372 \\
Pericardial effusion & 0.115 & 0.278 & 0.072 & 0.239 & 0.233 & 0.246 \\
\midrule
macro & 0.479 & 0.505 & 0.474 & 0.493 & 0.487 & 0.515 \\
\bottomrule
\end{tabular}

\caption{\textbf{Per-finding F1, precision and recall.} }
\label{tab:perfinding}
\end{table}

\section{Discussion and Conclusion}

A radiology report is a set of claims, and each claim must rest on evidence in the scan. RadCite builds report generation around this principle. Segmentation, detection and measurement run as mandatory stages, and their outputs become evidence anchors that the decoder reads and cites in its reasoning. Grounding therefore does not depend on whether the model chooses to look. 

Our approach improves macro-F1 over a ungrounded decoder about $8\times$ and $22\times$ on two frozen encoders, achieves a state-of-the-art macro-F1 of 0.479 and 0.493 with the two encoders, while training only about $1\%$ of the decoder. Our analysis also shows that language-overlap metrics can reward fluent reports that miss key abnormalities. With citable evidence, generated reports become verifiable claims rather than just fluent radiology texts. 

Beyond report-level agreement on the 18 findings, reader studies with radiologists are a natural next step to assess how well the cited measurements support each finding. RadCite also extends naturally to adaptive refinement, where segmentation, anomaly detection, anchor proposal and classification are exposed as callable tools. A model could request finer segmentation of a candidate abnormality, or re-inspect a region if the classifier verdict and the regional evidence disagree. Finally, the anchor representation is not specific to CT. Any medical modality with segmentation and quantitative measurement, such as PET or MRI, can supply citable evidence in the same form.

\section*{LLM Usage Statement}
Large language models were used as assistants in this work. Claude Opus 4.7, 4.8 and 5 (Anthropic), accessed through GitHub Copilot, were used for implementing and debugging the pipeline, training and evaluation code. Claude Opus 5.5 (Anthropic) was used to edit text for clarity and grammar, and to debug and format \LaTeX{} source. 

{
    \small
    \bibliographystyle{ieeenat_fullname}
    \bibliography{main}
}

\clearpage
\maketitlesupplementary
\appendix

\setcounter{table}{0}
\renewcommand{\thetable}{S\arabic{table}}
\renewcommand{\theHtable}{S\arabic{table}}
\setcounter{figure}{0}
\renewcommand{\thefigure}{S\arabic{figure}}
\renewcommand{\theHfigure}{S\arabic{figure}}
\setcounter{equation}{0}
\renewcommand{\theequation}{S\arabic{equation}}
\renewcommand{\theHequation}{S\arabic{equation}} 

\section{Data, Preprocessing and Pretrained Encoders}
\label{supp:data}

We use CT-RATE v2 \cite{hamamci_generalist_2026}, which contains paired chest CT volumes with radiology reports and 18 binary abnormality labels. We select one volume per subject, the first reconstruction of the first scan. The report target is the concatenation of the \emph{Findings} and \emph{Impressions} sections. We follow the CT-RATE data correction note to exclude the volumes flagged as head CT and volumes missing z-spacing. Evaluation uses the official validation split. %

For anomaly detector training, we use 500 scans from the training split whose 18 labels are negative on all visits. For the report generation training set, we exclude the subjects used in anomaly detector training, subjects with a flagged head scan, and subjects whose scan covers less than 200\,mm along the body axis. 2{,}100 subjects are then drawn from eligible scans by multi-label stratified sampling. %

Both vision encoders are frozen and read the CT at their own released input geometry (\cref{tab:supp_preproc}). Each produces a $24^3$ feature grid, cached once per subject and shared by every configuration. Anatomical structures are segmented with TotalSegmentator v2.12.0 \cite{wasserthal_totalsegmentator_2023} on the original volume, and the masks are mapped onto each encoder's grid to obtain anchor occupancies (Supp. \cref{supp:anchors}).

For Encoder~1, we use the pretrained COLIPRI-CRM image encoder and its own projector to extract a $24^3\times768$ spatial feature grid. For Encoder~2, we extract the parameters prefixed by \texttt{visual\_transformer} from the \texttt{CT-CLIP\_v2.pt} checkpoint, remove that prefix, and load them into the corresponding CT-ViT architecture. We freeze the encoder and use \texttt{return\_encoded\_tokens=True} to obtain a $24^3\times512$ spatial feature grid, rather than CT-CLIP's final image--text similarity score.

\begin{table}[h]
\centering
\scriptsize
\setlength{\tabcolsep}{9pt}
\begin{tabular}{lcc}
\toprule
 & Encoder~1 & Encoder~2 \\
\midrule
Spacing (mm) & $2.0\times2.0\times2.0$ & $0.75\times0.75\times1.5$ \\
Input size & $192^3$ & $480\times480\times240$ \\
Field of view (mm) & $384^3$ & $360^3$ \\
HU window & $[-1000,1000]$ & $[-1000,1000]$ \\
Intensity range & $[-1,1]$ & $[-1,1]$ \\
Feature grid & $24^3\times768$ & $24^3\times512$ \\
\bottomrule
\end{tabular}
\caption{Encoder input geometry. Volumes are resampled with linear interpolation and center-cropped or padded to the input size.}
\label{tab:supp_preproc}
\end{table}

\section{Anomaly Detection}
\label{supp:ad}

We trained a conditional diffusion model \cite{zheng_sac-diff_2026} with multi-octave simplex noise \cite{wyatt_anoddpm_2022}, conditioned on the segmentation masks. Each volume is resampled to $1.5\times1.5\times3.0$\,mm, center-cropped or padded to $256\times256\times120$ voxels, a $384\times384\times360$\,mm field of view, and rescaled to $[-1,1]$. The segmentation classes are merged into seven regions and the resulting map serves as the condition for the model: lung, heart with the atrial appendage, aorta, trachea, esophagus, pulmonary veins, and superior and inferior vena cava.

The detector follows a 2.5D design. Denoising is performed on 2D axial slices while volumetric context enters through the condition. For the prediction of one pseudo-healthy slice, we concatenate its neighboring 30 slices and their segmentation masks with the noisy image slice as the input. The base model is a UNet with 128 base channels, channel multipliers $(1,1,2,2,4,4)$, and self-attention with 64 channels per head at the $32^2$, $16^2$ and $8^2$ feature resolutions. The diffusion process has $T=1000$ steps with a cosine variance schedule. Gaussian noise is replaced by simplex noise $\mathcal{S}$ with 6 octaves, persistence $0.8$ and frequency $64$, $\epsilon \sim \text{Simplex}(\nu=2^{-6}, N=6, \gamma=0.8)$, and the network is trained to predict this noise with $\ell_2$ loss.

\textbf{Training.} We use AdamW with learning rate $10^{-4}$, $\beta=(0.9,0.999)$, a batch size of 24, gradient clipping at $1.0$, and 1{,}000 iterations per epoch. We keep an exponential moving average of the weights with decay $0.9999$ and use the EMA model after 360 epochs.

\textbf{Inference.} Every slice is noised in a single step to $t=500$ and then reconstructed by reverse process conditioned on $M$. The squared difference between the input and its reconstruction gives the anomaly heatmap, and the slices are stacked into the 3D volume heatmap $H$.  
\begin{table*}[t]
\centering
\small
\setlength{\tabcolsep}{8pt}
\begin{tabular}{llll}
\toprule
Token & Definition & Anchors & Cited for \\
\midrule
\texttt{vol} & region volume (cm$^3$) & all & hiatal hernia \\
\texttt{hu} & mean attenuation (HU) & all & -- \\
\texttt{anomaly} & peak anomaly score & anomaly & region selection \\
\texttt{core} & in-plane extent of HU$>-100$ core (mm) & anomaly & nodule \\
\texttt{emph} & fraction $<-950$\,HU & lung lobes & emphysema \\
\texttt{ggo} & fraction in $[-600,-250]$\,HU & lung lobes & opacity, fibrosis \\
\texttt{dense} & fraction $>-100$\,HU & lung lobes & consolidation, atelectasis \\
\texttt{sd} & attenuation std. & lung lobes & mosaic attenuation \\
\texttt{fluid} / \texttt{fluid-vol} & fraction / volume in $[0,30]$\,HU & lung lobes, heart & effusions \\
\texttt{calc} / \texttt{calc-vol} & fraction / volume $\ge130$\,HU & aorta, heart & calcifications \\
\texttt{ctr} & cardiothoracic ratio & heart & cardiomegaly \\
\bottomrule
\end{tabular}
\caption{Measurement tokens of an anchor record.}
\label{tab:supp_meas}
\end{table*}

\textbf{Region proposal.} The heatmap $H$ is first resampled to each encoder's input frame and smoothed by gray-level closing with a $3^3$ structuring element, giving $\tilde{H}$. The search is restricted to the thorax $\Omega$, the union of the thoracic structures used for conditioning, dilated by 12\,mm to include the pleura, chest wall and peribronchial tissue, truncated at the inferior extent of the lungs and with abdominal organs excluded. Since reconstruction error is systematically larger in aerated lung than in soft tissue, thresholds are set separately for each organ group $g$:
\begin{equation}
B=\bigcup_{g\in\mathcal{G}}\big\{v\in g:\tilde{H}(v)>\tau_g\big\},\quad \tau_g=Q_{99}\big(\tilde{H}|_g\big),
\label{eq:supp_thr}
\end{equation}
with $\mathcal{G}=\{\text{lung},\ \Omega\setminus\text{lung}\}$. The binary map $B$ is closed once and split into 26-connected components. Components smaller than $0.3\,\mathrm{cm}^3$, about the volume of an 8\,mm sphere, are discarded. The remaining components are ranked by conspicuity $c(R)=\bar{H}(R)\,|R|^{1/3}$, the mean heat times the cube root of the volume, so that a small bright speck cannot outrank a larger, moderately anomalous lesion. 8 most conspicuous components become anomaly-proposed anchors.

\section{Anchor Set}
\label{supp:anchors}

Each subject yields up to $K=18$ anchors: 8 anomaly-proposed regions (Supp. \cref{supp:ad}) followed by 10 anatomical regions. All anchors are built in the input frame of the encoder they are pooled from, so the masks, the CT intensities and the heatmap share the same voxel grid. We define the 10 anatomical anchors by grouping the segmentation classes into the structures that radiology reports and pathology findings refer to: the 5 lung lobes (left upper, left lower, right upper, right middle and right lower), the heart with the left atrial appendage, the aorta, the mediastinal vessels (the pulmonary veins and the superior and inferior venae cavae), the trachea and the esophagus. %
An anomaly-proposed anchor is labeled with the anatomical group it overlaps most. If that structure belongs to no group, it carries the segmentator class or unlabeled when it overlaps no segmented structure.

For each anchor, measurements are taken on the CT in Hounsfield units. Each anchor record reports the region volume size, the mean attenuation and for anomaly-proposed anchors, the peak anomaly score and an approximate lesion diameter (\cref{tab:supp_meas}). Attenuation-band fractions and derived volumes are added on the anatomy that can host a finding citing them and every printed number is a potential citation. The cardiothoracic ratio is measured per subject, as the widest transverse extent of the heart divided by the inner thoracic width on the same axial slice, and is included in the heart anchor. Each anchor is rendered as one line: 
\begin{center}
\scriptsize\texttt{\begin{tabular}{@{}l@{}}
{[REGION\_k]} label | source | vol $V$cm3, core $D$mm, hu $M$,\\
\ \ emph $a$\%, ggo $b$\%, dense $c$\%, fluid $d$\%, calc $e$\%, sd $s$,\\
\ \ calc-vol $V_c$cm3, fluid-vol $V_f$cm3, ctr $r$
\end{tabular}}
\end{center}

where \texttt{source} is \texttt{organ} for anatomical anchors and \texttt{anomaly} for anomaly-proposed anchors, in which case it is followed by the peak anomaly score within the region. Each line carries a subset of these fields defined for its anchor, as listed in \cref{tab:supp_meas}. %
The reasoning trace quotes these tokens verbatim, so a cited value can be checked against the line it came from.

\begin{table}[h]
\centering
\scriptsize
\setlength{\tabcolsep}{3pt}
\renewcommand{\arraystretch}{1.1}
\begin{tabular}{@{}lcccc@{}}
\toprule
Finding & probable & likely & equivocal & unlikely \\
\midrule
Medical material & 0.76 \tiny(70) & 0.52 \tiny(184) & 0.20 \tiny(138) & 0.02 \tiny(1708) \\
Arterial wall calcification & 0.92 \tiny(300) & 0.64 \tiny(254) & 0.33 \tiny(145) & 0.05 \tiny(1401) \\
Cardiomegaly & 0.84 \tiny(86) & 0.52 \tiny(112) & 0.27 \tiny(101) & 0.02 \tiny(1801) \\
Pericardial effusion & 0.25 \tiny(4) & 0.31 \tiny(115) & 0.20 \tiny(247) & 0.03 \tiny(1734) \\
Coronary artery wall calcification & 0.86 \tiny(297) & 0.63 \tiny(159) & 0.52 \tiny(121) & 0.05 \tiny(1523) \\
Hiatal hernia & 0.71 \tiny(68) & 0.26 \tiny(351) & 0.21 \tiny(394) & 0.05 \tiny(1287) \\
Lymphadenopathy & 0.67 \tiny(78) & 0.54 \tiny(470) & 0.26 \tiny(325) & 0.11 \tiny(1227) \\
Emphysema & 0.73 \tiny(82) & 0.44 \tiny(304) & 0.22 \tiny(423) & 0.08 \tiny(1291) \\
Atelectasis & 0.71 \tiny(114) & 0.50 \tiny(316) & 0.32 \tiny(584) & 0.07 \tiny(1086) \\
Lung nodule & 0.77 \tiny(160) & 0.60 \tiny(815) & 0.36 \tiny(733) & 0.17 \tiny(392) \\
Lung opacity & 0.87 \tiny(542) & 0.49 \tiny(216) & 0.28 \tiny(308) & 0.08 \tiny(1034) \\
Pulmonary fibrotic sequela & 0.80 \tiny(61) & 0.44 \tiny(616) & 0.28 \tiny(613) & 0.10 \tiny(810) \\
Pleural effusion & 0.93 \tiny(186) & 0.39 \tiny(23) & 0.53 \tiny(17) & 0.01 \tiny(1874) \\
Mosaic attenuation pattern & 0.75 \tiny(8) & 0.38 \tiny(155) & 0.28 \tiny(169) & 0.02 \tiny(1768) \\
Peribronchial thickening & -- & 0.30 \tiny(224) & 0.20 \tiny(329) & 0.04 \tiny(1547) \\
Consolidation & 0.79 \tiny(82) & 0.61 \tiny(280) & 0.34 \tiny(187) & 0.03 \tiny(1551) \\
Bronchiectasis & 0.36 \tiny(11) & 0.35 \tiny(194) & 0.16 \tiny(290) & 0.06 \tiny(1605) \\
Interlobular septal thickening & 0.38 \tiny(13) & 0.38 \tiny(114) & 0.26 \tiny(167) & 0.03 \tiny(1806) \\
\midrule
Pooled & 0.83  & 0.48 & 0.28 & 0.05  \\
\bottomrule
\end{tabular}
\caption{Observed rate of each finding (and number of scans) within each verdict band on the training subjects.}
\label{tab:supp_bands}
\end{table}

\begin{table*}[h]
\centering
\scriptsize
\setlength{\tabcolsep}{4pt}
\resizebox{\textwidth}{!}{%
\begin{tabular}{lllllll}
\toprule
Finding & Eligible anatomy & Source & Ranking signal & Cited quantity & Support & Severity scale \\
\midrule
Medical material & any & anomaly & mean HU (requires $>150$) & N/A & N/A & N/A \\
Arterial wall calcification & aorta & organ & \texttt{calc} & \texttt{calc-vol} & N/A & mild $\le0.5$, moderate $\le2$, extensive $>2$ (cm$^3$) \\
Coronary artery wall calcification & heart & organ & \texttt{calc} & \texttt{calc-vol} & N/A & mild $\le0.5$, moderate $\le2$, extensive $>2$ (cm$^3$) \\
Cardiomegaly & heart & organ & N/A & \texttt{ctr} & $>0.50$ & upper-normal $\le0.50$, enlarged $\le0.60$, markedly enlarged $>0.60$ \\
Pericardial effusion & heart & any & \texttt{fluid} $+\,0.2\,a$ & \texttt{fluid-vol}, \texttt{hu} & $>0$\,cm$^3$ & simple $\le20$, complex $\le35$, hemorrhagic/complex $>35$ (HU) \\
Pleural effusion & lobes & anomaly & \texttt{fluid} $+\,0.2\,a$ & \texttt{fluid-vol}, \texttt{hu} & $>0$\,cm$^3$ & simple $\le20$, complex $\le35$, hemorrhagic/complex $>35$ (HU) \\
Hiatal hernia & esophagus & organ & \texttt{vol} & \texttt{vol} & $>35$\,cm$^3$ & N/A \\
Emphysema & lobes & organ & \texttt{emph} & \texttt{emph} & $>2\%$ & trace $\le2$, mild $\le10$, moderate $\le25$, severe $>25$ (\%) \\
Lung opacity & lobes & any & \texttt{ggo} & \texttt{ggo} & $>1\%$ & N/A \\
Consolidation & lobes & anomaly & \texttt{dense} $+\,0.1\,a$ & \texttt{dense}, \texttt{hu} & $>1\%$ & N/A \\
Atelectasis & lobes & anomaly & \texttt{dense} $+\,0.1\,a$ & \texttt{dense}, \texttt{hu} & $>1\%$ & N/A \\
Lung nodule & lobes & anomaly & $a+0.5\,[\texttt{core}]-0.05\,\texttt{vol}$ & \texttt{hu} & N/A & calcified $>200$, solid $>-100$, subsolid/ground-glass $\le-100$ (HU) \\
Mosaic attenuation pattern & lobes & organ & \texttt{sd} & \texttt{sd} & N/A & N/A \\
Pulmonary fibrotic sequela & lobes & any & \texttt{ggo} & region only & N/A & N/A \\
Interlobular septal thickening & lobes & organ & N/A & region only & N/A & N/A \\
Peribronchial thickening & trachea, lobes & any & airway $+\,0.1\,a$ & region only & N/A & N/A \\
Bronchiectasis & trachea, lobes & any & airway $+\,0.1\,a$ & region only & N/A & N/A \\
Lymphadenopathy & mediastinal vessels & organ & N/A & region only & N/A & N/A \\
\bottomrule
\end{tabular}}
\caption{Per-finding citation rules of the reasoning trace. $a$ is the peak anomaly score of the anchor, $[\texttt{core}]$ is 1 if the anchor has a soft-tissue core, and airway is 1 for the trachea anchor.}
\label{tab:supp_rules}
\end{table*}

\section{Finding Classifier}
\label{supp:clf}
The classifier is a 3-layer multi-label MLP trained on feature vectors $\phi$ computed on lung, heart, aorta, trachea, esophagus, pulmonary veins, and superior and inferior vena cava. These features are: 
\begin{enumerate}
\item Radiomic scalars measured on the segmented CT: the cardiothoracic ratio, the heart-to-lung volume ratio, the heart and lung volumes, the low attenuation lung fractions below $-950$, $-910$ and $-856$\,HU, the mean and standard deviation of lung attenuation, the calcified volumes of the aorta and the heart, the effusion and pericardial fluid volumes, the mediastinal soft tissue volume, the volumes above $300$ and $800$\,HU, and the soft tissue fraction and volume inside the lung;
\item Region occupancies, the fraction of the encoder grid covered by each region;
\item Regional anomaly statistics, the occupancy-weighted mean and the maximum of $H$ in each region $r$, where the mean is $\bar{H}_r={\sum_c m_r(c)\,H(c)}/{\sum_c m_r(c)}$ with $m_r(c)$ the fraction of grid cell $c$ covered by region $r$;
\item Global anomaly statistics, the mean, maximum, 95th percentile and the fraction of the grid above the mean of $H$;
\item Principal components of the region visual embeddings. For each $r$, the embedding $\bar{G}_r=\sum_c m_r(c)\,G(c)/\sum_c m_r(c)$ is the occupancy-weighted average of the encoder grid features $G(c)$, pooled in the same way as an anchor token. The seven embeddings are concatenated into one vector, standardized, and projected onto its first 128 principal components.

\end{enumerate}

We train the MLP, which has two hidden layers of width 256, to map $\phi$ to 18 logits, $p_f=\sigma\big(\mathrm{MLP}(\phi)\big)_f$. Each layer has batch normalization, ReLU and dropout $0.3$. It is trained with a binary cross-entropy loss in which the positive term of each finding is weighted by its negative-to-positive ratio in the training set, clipped to $[1,50]$. We use AdamW with learning rate $10^{-3}$ and weight decay $10^{-4}$, with early stopping on the macro-AUC of a random 15\% of the training subjects, checked every 5 epochs with a patience of 25. %
Probabilities are calibrated per finding by isotonic regression fitted on out-of-fold training predictions. %

The operating threshold of finding $f$ is $\tau_f=Q_{1-\pi_f}(p_f)$, the quantile at which the predicted positive rate equals the training prevalence $\pi_f$, so that a finding with very low prevalence can be called positive. Verdicts are rendered as
\begin{equation}
\mathrm{band}(p_f)=
\begin{cases}
\text{probable} & p_f\ge\tau_f+\tfrac{1}{2}(1-\tau_f),\\
\text{likely} & \tau_f\le p_f<\tau_f+\tfrac{1}{2}(1-\tau_f),\\
\text{equivocal} & \tfrac{1}{2}\tau_f<p_f<\tau_f,\\
\text{unlikely} & p_f\le\tfrac{1}{2}\tau_f.
\end{cases}
\label{eq:supp_band}
\end{equation}
The threshold $\tau_f$ is itself a band edge, so the classifier's decision remains explicit in the prompt. The bands are relative to $\tau_f$ rather than absolute, otherwise a calibrated probability for a finding of $8\%$ prevalence essentially never reaches a fixed high cut-off. During training, verdicts are rendered from the cross-fitted out-of-fold predictions and at inference from the predictions of the classifier trained on all training subjects. On the training subjects, the observed rate of the finding pooled over the 18 findings is $0.83$, $0.48$, $0.28$ and $0.05$ for the four bands from probable to unlikely, the bands carry graded and well-separated evidence. The per-finding rates are listed in \cref{tab:supp_bands}.

The verdicts are listed in a single block in the prompt, grouped by band, each finding with its probability. For cardiomegaly and pleural effusion, each of which has a validated single biomarker, the block also prints that biomarker and its deviation from the training cohort, so these verdicts can be checked against a named quantity:
\begin{center}
\scriptsize\texttt{\begin{tabular}{@{}l@{}}
Classifier suggests:\\
\ \ probable: arterial wall calcification 0.94,\\
\ \ \ \ coronary artery wall calcification 0.87,\\
\ \ \ \ hiatal hernia 0.76\\
\ \ likely: emphysema 0.33, atelectasis 0.45,\\
\ \ \ \ lung nodule 0.53, pulmonary fibrotic sequela 0.33\\
\ \ equivocal: cardiomegaly 0.21 (heart volume /\\
\ \ \ \ lung volume 0.17, +0.5 SD vs cohort),\\
\ \ \ \ lymphadenopathy 0.24, mosaic attenuation pattern 0.26\\
\ \ unlikely: medical material 0.03, pericardial\\
\ \ \ \ effusion 0.02, lung opacity 0.17, pleural effusion\\
\ \ \ \ 0.00 (soft-tissue fraction inside the lung mask\\
\ \ \ \ 0.01, -0.2 SD vs cohort), peribronchial thickening\\
\ \ \ \ 0.06, consolidation 0.01, bronchiectasis 0.05,\\
\ \ \ \ interlobular septal thickening 0.02
\end{tabular}}
\end{center}

\begin{table*}[t]
\centering
\scriptsize
\setlength{\fboxsep}{0.6pt}%
\newcommand{\hlr}[2]{\colorbox{#1}{\strut #2}}%
\resizebox{\textwidth}{!}{%
\begin{tabular}{@{}l@{}}
\toprule
\textbf{Cited region anchors}\\
\texttt{\hlr{rk4}{[REGION\_4] right lower lobe} | anomaly 1.20 | vol 2cm3, core 18mm, \hlr{rk4}{hu -494}, emph 3\%, ggo 31\%, dense 18\%, fluid 3\%, sd 314, fluid-vol 0cm3}\\
\texttt{\hlr{rk5}{[REGION\_8] left upper lobe} | organ | vol 1423cm3, hu -924, \hlr{rk5}{emph 53\%}, ggo 2\%, dense 0\%, fluid 0\%, sd 122, fluid-vol 1cm3}\\
\texttt{\hlr{rk2}{[REGION\_12] right lower lobe} | organ | vol 1587cm3, hu -875, emph 22\%, ggo 3\%, dense 1\%, fluid 0\%, sd 140, \hlr{rk2}{fluid-vol 2cm3}}\\
\texttt{\hlr{rk1}{[REGION\_14] aorta} | organ | vol 212cm3, hu 42, calc 8\%, \hlr{rk1}{calc-vol 17.7cm3}}\\
\midrule
\textbf{Target}\\
\texttt{REASONING:}\\
\texttt{\ \ \hlr{rk1}{[REGION\_14] aorta} | \hlr{rk1}{calc-vol 17.7cm3} (extensive) -> Arterial wall calcification.}\\
\texttt{\ \ \hlr{rk5}{[REGION\_8] left upper lobe} | \hlr{rk5}{emph 53\%} (severe) -> Emphysema.}\\
\texttt{\ \ \hlr{rk4}{[REGION\_4] right lower lobe} | \hlr{rk4}{hu -494} (subsolid/ground-glass) -> Lung nodule.}\\
\texttt{\ \ \hlr{rk2}{[REGION\_12] right lower lobe} | \hlr{rk2}{fluid-vol 2cm3} -> no Pleural effusion.}\\
\texttt{REPORT: FINDINGS: Trachea and main bronchi are open. No pathological lymph node was detected in the mediastinum. The heart is in natural}\\
\texttt{appearance. \hlr{rk1}{Calcific atheroma plaques were observed in the main vascular structures.} \hlr{rk2}{Pleural effusion-thickening was not detected in both}}\\
\texttt{hemithorax. In the evaluation of both lung parenchyma; \hlr{rk5}{Appearances of panlobular emphysema were observed, especially in the upper lobes of}}\\
\texttt{\hlr{rk5}{the bilateral lungs.} \hlr{rk4}{A low-density nodule with a diameter of 4 mm in the medial segment of the right lung lower lobe} ... }\\
\texttt{IMPRESSION: Atherosclerosis Emphysema Bilateral pulmonary parenchymal nodules ...}\\
\bottomrule
\end{tabular}}
\caption{Training target of one subject. Ground truth labels: arterial wall calcification, emphysema, lung nodule. }
\label{tab:supp_trace_ex}
\end{table*}

\section{Reasoning Trace Construction}
\label{supp:trace}

The reasoning trace is built deterministically for every training subject from its labels, its anchors and its reference report. No language model is involved. 
Each positive step names the cited anatomy and the measured quantity that supports the finding, i.e. \texttt{[REGION\_k] anatomy | quantity (severity) -> Finding}, and each negative step quotes the measured quantity that rules the finding out, \eg \texttt{fluid-vol 4cm3 -> no Pleural effusion}.
Every quantity is copied from the regional anchor it cites (Supp. \cref{supp:anchors}) in the same token vocabulary, so each step is a verbatim, checkable substring of the prompt.

\textbf{Positive steps.} For each finding labeled present, a per-finding rule (\cref{tab:supp_rules}) selects the anchor to cite in three stages. (i)~Only anchors whose anatomy can host the finding are eligible. (ii)~Among them, anchors of the preferred source are kept: anomaly-proposed anchors for focal findings, and anatomical anchors for diffuse or organ-level findings. If none remain, the source preference is dropped while the anatomy constraint is kept. (iii)~The remaining candidates are ranked by the finding's evidence signal and the highest-ranked anchor is cited. For findings whose appearance is localized, the signal adds the anomaly score to the measured quantity, so that among regions with similar attenuation the one the detector flags is cited. The step then quotes the finding's quantity and, where a grading scale is defined, a severity word derived from the number exactly as printed. For effusions, the character word (simple, complex or hemorrhagic) is added only when the cited region's mean attenuation is at least 0\,HU, \ie when the region is plausibly fluid. Otherwise the fluid volume alone is quoted. If the cited number does not exceed the finding's support threshold, the step is kept but marked below quantitative threshold - qualitative call. Findings without a reliable CT quantity, \eg lymphadenopathy, are cited by region only.

\textbf{Negative steps.} A large part of a radiology report consists of explicit negations, so the trace also grounds absence. A negative step is emitted if: (i)~The finding is labeled absent and explicitly negated in the reference report. (ii)~The eligible region with the \emph{largest} value of the finding's quantity is at or below a denial threshold, so the statement holds for every eligible region. %
When the measurement contradicts the report, no negative step is written. %

\Cref{tab:supp_trace_ex} shows the training target of one subject with the region lines it cites.

\begin{table*}[t]
\centering\footnotesize
\setlength{\tabcolsep}{4pt}
\renewcommand{\arraystretch}{1}
\resizebox{\textwidth}{!}{%
\begin{tabular}{l ccccc cccccc}
\toprule
& \multicolumn{5}{c}{Clinical} & \multicolumn{6}{c}{Language} \\
\cmidrule(lr){2-6}\cmidrule(lr){7-12}
Configuration & macro-F1 & micro-F1 & prec. & rec. & acc. & BLEU-1 & BLEU-2 & BLEU-3 & BLEU-4 & ROUGE-L & CIDEr-D \\
\midrule
\multicolumn{12}{l}{\textit{Encoder~1}}\\
$\emptyset$ (Ungrounded)  & 0.060 & 0.148 & 0.384 & 0.092 & 0.810 & 0.399 & 0.310 & 0.256 & 0.221 & 0.378 & 0.222 \\
HA & 0.180 & 0.304 & 0.457 & 0.227 & 0.813 & 0.459 & 0.339 & 0.264 & 0.216 & 0.350 & 0.220 \\
RA & 0.219 & 0.297 & 0.459 & 0.219 & 0.813 & 0.447 & 0.341 & 0.275 & 0.232 & 0.376 & 0.205 \\
RA+HA & 0.283 & 0.413 & 0.506 & 0.349 & 0.822 & 0.430 & 0.308 & 0.230 & 0.180 & 0.319 & 0.088 \\
RA+CV & 0.315 & 0.414 & 0.507 & 0.350 & 0.822 & 0.495 & 0.372 & 0.295 & 0.244 & 0.363 & 0.157 \\
RA+RT & 0.443 & 0.515 & 0.517 & 0.512 & 0.826 & 0.522 & 0.384 & 0.295 & 0.237 & 0.341 & 0.131 \\
RA+CV+RT & 0.465 & 0.524 & 0.521 & 0.527 & 0.828 & 0.532 & 0.403 & 0.320 & 0.266 & 0.381 & 0.194 \\
RA+CV+HA & 0.320 & 0.418 & 0.592 & 0.323 & 0.838 & 0.474 & 0.360 & 0.288 & 0.241 & 0.367 & 0.196 \\
RA+CV+RT+HA, prefix delivery & 0.454 & 0.538 & 0.543 & 0.533 & 0.836 & 0.502 & 0.375 & 0.293 & 0.239 & 0.364 & 0.094 \\
\rowcolor{oursbg}\textbf{RadCite} & 0.479 & 0.541 & 0.550 & 0.533 & 0.838 & 0.508 & 0.383 & 0.302 & 0.250 & 0.373 & 0.254 \\
\addlinespace[2pt]

\midrule
\multicolumn{12}{l}{\textit{Encoder~2}}\\
$\emptyset$ (Ungrounded) & 0.022 & 0.090 & 0.442 & 0.050 & 0.818 & 0.404 & 0.313 & 0.259 & 0.223 & 0.376 & 0.248 \\
HA & 0.034 & 0.202 & 0.450 & 0.131 & 0.815 & 0.491 & 0.364 & 0.284 & 0.227 & 0.329 & 0.066 \\
RA & 0.118 & 0.198 & 0.571 & 0.120 & 0.826 & 0.429 & 0.341 & 0.288 & 0.253 & 0.412 & 0.311 \\
RA+HA & 0.153 & 0.224 & 0.350 & 0.165 & 0.795 & 0.457 & 0.339 & 0.267 & 0.219 & 0.345 & 0.179 \\
RA+CV & 0.298 & 0.373 & 0.589 & 0.272 & 0.835 & 0.459 & 0.363 & 0.303 & 0.264 & 0.414 & 0.263 \\
RA+RT & 0.375 & 0.446 & 0.413 & 0.485 & 0.784 & 0.496 & 0.371 & 0.292 & 0.240 & 0.356 & 0.075 \\
RA+CV+RT & 0.459 & 0.521 & 0.542 & 0.500 & 0.834 & 0.466 & 0.351 & 0.277 & 0.230 & 0.368 & 0.112 \\
RA+CV+HA & 0.354 & 0.484 & 0.522 & 0.451 & 0.827 & 0.526 & 0.386 & 0.296 & 0.237 & 0.339 & 0.221 \\
RA+CV+RT+HA, prefix delivery & 0.489 & 0.549 & 0.535 & 0.563 & 0.834 & 0.513 & 0.385 & 0.305 & 0.252 & 0.370 & 0.222 \\
\rowcolor{oursbg}\textbf{RadCite} & 0.493 & 0.545 & 0.519 & 0.573 & 0.828 & 0.508 & 0.394 & 0.320 & 0.272 & 0.402 & 0.218 \\
\addlinespace[2pt]
\bottomrule
\end{tabular}}
\caption{\textbf{Full metrics for ablation configurations.} HA: heatmap adapter, RA: region anchors, CV: classifier verdict, RT: reasoning target.}
\label{tab:supp_full}
\end{table*}

\begin{table*}[t]
\centering\footnotesize
\setlength{\tabcolsep}{3pt}
\renewcommand{\arraystretch}{1}
\resizebox{\textwidth}{!}{%
\begin{tabular}{l ccccccc ccccccc}
\toprule
& \multicolumn{7}{c}{Encoder~1} & \multicolumn{7}{c}{Encoder~2} \\
\cmidrule(lr){2-8}\cmidrule(lr){9-15}
finding & $\emptyset$ & HA & RA & +CV & +HA & +RT & RadCite & $\emptyset$ & HA & RA & +CV & +HA & +RT & RadCite \\
\midrule
Lung nodule & 0.443 & 0.379 & 0.310 & 0.530 & 0.416 & 0.566 & 0.505 & 0.396 & 0.609 & 0.096 & 0.385 & 0.613 & 0.530 & 0.569  \\
Lung opacity & 0.142 & 0.633 & 0.611 & 0.715 & 0.696 & 0.661 & 0.730 & 0.000 & 0.000 & 0.644 & 0.738 & 0.732 & 0.647 & 0.673  \\
Pulmonary fibrotic sequela & 0.011 & 0.200 & 0.223 & 0.251 & 0.257 & 0.415 & 0.391 & 0.000 & 0.000 & 0.006 & 0.245 & 0.028 & 0.435 & 0.474  \\
Arterial wall calcification & 0.000 & 0.217 & 0.095 & 0.421 & 0.609 & 0.749 & 0.756 & 0.000 & 0.000 & 0.051 & 0.287 & 0.690 & 0.761 & 0.768  \\
Lymphadenopathy & 0.000 & 0.125 & 0.000 & 0.146 & 0.037 & 0.480 & 0.486 & 0.000 & 0.000 & 0.043 & 0.282 & 0.449 & 0.424 & 0.471  \\
Coronary artery wall calcification & 0.055 & 0.043 & 0.080 & 0.382 & 0.624 & 0.735 & 0.730 & 0.000 & 0.000 & 0.038 & 0.140 & 0.683 & 0.735 & 0.740  \\
Atelectasis & 0.045 & 0.419 & 0.289 & 0.328 & 0.416 & 0.426 & 0.510 & 0.000 & 0.000 & 0.129 & 0.368 & 0.489 & 0.458 & 0.467  \\
Emphysema & 0.229 & 0.379 & 0.310 & 0.423 & 0.283 & 0.401 & 0.444 & 0.000 & 0.000 & 0.046 & 0.369 & 0.441 & 0.426 & 0.425  \\
Consolidation & 0.060 & 0.466 & 0.630 & 0.596 & 0.616 & 0.584 & 0.525 & 0.000 & 0.000 & 0.455 & 0.346 & 0.452 & 0.569 & 0.616  \\
Hiatal hernia & 0.000 & 0.070 & 0.000 & 0.108 & 0.011 & 0.401 & 0.390 & 0.000 & 0.000 & 0.000 & 0.032 & 0.300 & 0.351 & 0.400  \\
Bronchiectasis & 0.000 & 0.066 & 0.245 & 0.282 & 0.259 & 0.290 & 0.297 & 0.000 & 0.000 & 0.000 & 0.261 & 0.123 & 0.226 & 0.300  \\
Peribronchial thickening & 0.000 & 0.016 & 0.276 & 0.195 & 0.131 & 0.328 & 0.312 & 0.000 & 0.000 & 0.044 & 0.081 & 0.145 & 0.292 & 0.284  \\
Cardiomegaly & 0.099 & 0.000 & 0.016 & 0.134 & 0.077 & 0.546 & 0.654 & 0.000 & 0.000 & 0.076 & 0.476 & 0.146 & 0.597 & 0.567  \\
Pleural effusion & 0.000 & 0.092 & 0.642 & 0.663 & 0.684 & 0.732 & 0.745 & 0.000 & 0.000 & 0.354 & 0.768 & 0.524 & 0.733 & 0.722  \\
Mosaic attenuation pattern & 0.000 & 0.000 & 0.170 & 0.162 & 0.310 & 0.275 & 0.256 & 0.000 & 0.000 & 0.000 & 0.302 & 0.000 & 0.295 & 0.360  \\
Medical material & 0.000 & 0.056 & 0.018 & 0.073 & 0.117 & 0.296 & 0.488 & 0.000 & 0.000 & 0.054 & 0.109 & 0.152 & 0.364 & 0.473  \\
Interlobular septal thickening & 0.000 & 0.078 & 0.000 & 0.257 & 0.220 & 0.234 & 0.288 & 0.000 & 0.000 & 0.098 & 0.179 & 0.129 & 0.252 & 0.332  \\
Pericardial effusion & 0.000 & 0.000 & 0.029 & 0.000 & 0.000 & 0.255 & 0.115 & 0.000 & 0.000 & 0.000 & 0.000 & 0.271 & 0.165 & 0.239  \\
\midrule
macro-F1 & 0.060 & 0.180 & 0.219 & 0.315 & 0.320 & 0.465 & 0.479 & 0.022 & 0.034 & 0.118 & 0.298 & 0.354 & 0.459 & 0.493 \\
\bottomrule
\end{tabular}}
\caption{\textbf{Per-finding F1 of the ablation configurations.} $\emptyset$: ungrounded decoder; HA: heatmap adapter alone; RA: region anchors; +CV: RA+CV; +HA: RA+CV+HA; +RT: RA+CV+RT; RadCite: RA+CV+RT+HA.}
\label{tab:supp_perfinding}
\end{table*}

\section{Architecture and Training}
\label{supp:impl}

\textbf{Decoder.} The decoder is Qwen3-8B \cite{yang_qwen3_2025} which has 36 layers, 32 attention heads for Q and 8 for KV. It is kept frozen and used in non-thinking chat mode. LoRA adapters of rank 16, $\alpha=32$ and dropout $0.05$ are attached to all attention projections (query, key, value, output) and all MLP projections (gate, up, down) of every layer.

\textbf{Visual tokens.} The frozen encoder grid $G\in\mathbb{R}^{24^3\times C}$ ($C=768$ for Encoder~1 and $512$ for Encoder~2) is summarized into 256 global visual tokens by an attentional pooler with 256 learned queries and 8 heads, followed by layer normalization and a two-layer MLP with GELU that maps to the decoder's hidden size. Each of the $K$ region tokens is the occupancy-weighted average of the grid features under its anchor (\cref{eq:pool}). The occupancy $m_k(c)$ is the fraction of the voxels of grid cell $c$ covered by the anchor mask. Each cell spans $8\times 8 \times 8$ input voxels for Encoder~1 and $20\times20\times10$ for Encoder~2. The region tokens pass through the same layer normalization and MLP. The visual block thus holds $256+K$ tokens.

\textbf{Gated cross-attention.} Visual features reach the decoder through gated cross-attention blocks attached to every fourth decoder layer, giving 9 blocks. Each block computes
\begin{equation}
h\leftarrow h+\tanh(g)\,W_o\,\mathrm{Attn}\big(W_q\bar{h},\,W_k\bar{V},\,W_v\bar{V}\big),
\end{equation}
where $h$ is the decoder hidden state, $V$ the visual block, $\bar{h}=\mathrm{LN}(h)$ and $\bar{V}=\mathrm{LN}(V)$ their layer-normalized versions, and the attention is bottlenecked to a width of 128 with 8 heads. The scalar gate $g$ is initialized to zero. In the cross-attention route, the prompt carries the symbolic evidence only. In the prefix route, the visual tokens are prepended to the prompt embeddings instead.

\textbf{Heatmap adapters.} Encodings (1) and (2) of \cref{sec:dense} map $H$ to a residual per grid cell.
{\renewcommand{\labelenumi}{(\arabic{enumi})}%
\begin{enumerate}\itemsep0pt
\item \emph{Convolutional adapter.} $H$ is processed at its full resolution by three $3 \times 3 \times 3$ convolutions with 32, 64 and 64 output channels, the first two with stride 2, each followed by group normalization and a SiLU. The output is pooled adaptively to $24^3$, projected to $C$ channels by a $1 \times 1 \times 1$ convolution and passed through a zero-initialized $1 \times 1 \times 1$ convolution, whose output is added to $G$.
\item \emph{Pooled convolutional adapter} (used in RadCite). $H$ is pooled to the $24^3$ grid as three channels per cell, the mean, the maximum and the standard deviation, which keep small intense lesions distinguishable from a diffuse haze. Two $1 \times 1 \times 1$ convolutions with 64 channels and a SiLU in between map them to a residual $r(c)$ with $C$ channels, which is added through a bounded gate,
\begin{equation}
G'(c)=G(c)+0.5\tanh(g_H)\,\|G(c)\|\,\frac{r(c)}{\|r(c)\|},
\end{equation}
with the gate $g_H$ initialized to zero.
\item \emph{Heatmap tokens.} The grid is partitioned into 32 blocks, each summarized by the mean and maximum of the three pooled channels of (2). Each block is then mapped to one token by a two-layer MLP with 64 hidden units and a SiLU, to which a learned per-block embedding is added. The 32 tokens are appended to the visual block.
\end{enumerate}}

\textbf{Optimization.} Trainable modules are the LoRA weights, the projector, the cross-attention blocks and, where used, the heatmap adapter. The learning rate is fixed at $10^{-4}$ with no warm-up or schedule, and the AdamW weight decay is $0.01$. The scalar gates use a learning rate of $10^{-2}$. Every configuration is trained on the 2{,}100 training subjects for 10 epochs. Training uses an NVIDIA A100 GPU. %

\section{Evaluation Protocol}
\label{supp:eval}
All configurations are evaluated with the same protocol. Each generated result is reduced to the text after its \texttt{REPORT:} marker so the reasoning trace is not scored. The reference is the \emph{Findings} and \emph{Impressions} sections of the CT-RATE report.

\textbf{Metrics.} Generated reports are labeled with the official CT-RATE text classifier \cite{hamamci_generalist_2026}. Macro-F1 averages per-finding F1 over the 18 findings. Micro-F1, precision, recall and accuracy pool all subject-finding pairs. The macro row of \cref{tab:perfinding} instead averages the per-finding precision and recall. Text is lower-cased and tokenized into words and numbers. BLEU-$n$ is corpus-level with the standard brevity penalty. ROUGE-L is the mean sentence-level LCS F-measure with $\beta=1.2$. CIDEr-D uses one reference per subject, count clipping, a Gaussian length penalty with $\sigma=6$ and $\times10$ scaling.

\textbf{Significance.} When comparing two configurations, we use a subject-level paired bootstrap. The test subjects are resampled with replacement 2{,}000 times. On each draw, both configurations are scored and the difference in the metric is recorded. A difference is marked significant (\textsuperscript{*}) when the 95\% percentile interval of the 2{,}000 differences excludes zero. Pairing on subjects removes the variance due to subject difficulty, which is shared by the two configurations.

\section{Full Ablation and Per-finding Results}
\label{supp:results}

\Cref{tab:supp_full} lists the absolute scores of the ablation configurations on both Encoder 1 and 2. \Cref{tab:supp_perfinding} extends \cref{tab:perfinding} to include different configurations' per finding results. The gains are largest for findings that are measured directly in the anchors, \eg cardiomegaly rises from $0.099$ to $0.654$ on Encoder~1 with the cardiothoracic ratio (ctr), and pleural effusion from $0.000$ to $0.745$ and $0.722$ with the fluid-density volume (fluid-vol).

\section{Citation Consistency Evaluation}
\label{supp:citation} 
We audit the full RadCite decodes on all test subjects per encoder against the region records reconstructed from the corresponding anchor cache. A cited index is valid if it refers to a listed region, and the anatomy matches if the quoted label equals the label of that region. Each quoted measurement, \eg hu, emph or fluid-vol, must carry the same value as the same field in the cited region line. The positive findings concluded in the trace are labeled in the generated report to check that the report states what the trace concludes. \Cref{tab:supp_citation} shows that nearly every step cites a region. The remaining uncited steps explicitly state that medical material has no matched region proposal. All cited indices are valid, and the quoted anatomy and measurements agree with the cited region in over 99.6\% of the cases. The measurements in a trace are thus read from the evidence rather than generated freely.

\begin{table}[t]
\centering
\scriptsize
\setlength{\tabcolsep}{3pt}
\renewcommand{\arraystretch}{1}
\resizebox{\columnwidth}{!}{%
\begin{tabular}{lcc}
\toprule
Measure & Encoder 1 & Encoder 2 \\
\midrule
Steps with a region citation & 99.51\%  & 98.80\%   \\
Valid cited region index & 100.00\%  & 100.00\%  \\
Anatomy matches cited region & 99.98\%  & 99.98\%  \\
Cited steps with a measurement & 76.14\%  & 74.12\%  \\
Quoted measurements match & 99.75\%  & 99.67\%  \\
Trace finding present in report & 91.34\%   & 88.66\%  \\
\bottomrule
\end{tabular}}
\caption{\textbf{Citation consistency of RadCite.} Counts are pooled over the test subjects. Measurement agreement is counted per quoted value.}
\label{tab:supp_citation}
\end{table}

\section{Additional Examples}
\label{supp:qual}

\definecolor{caserule}{HTML}{7BAFDD}
\newsavebox{\caseboxA}
\newcommand{\casecodesize}{\fontsize{5.2}{6.2}\selectfont}
\newcommand{\casetextsize}{\fontsize{6.3}{7.4}\selectfont}
\newcommand{\casedashrule}{\noindent{\color{caserule}\xleaders\hbox to 5pt{\hss\rule{3pt}{0.5pt}\hss}\hskip\linewidth}}
\newsavebox{\caseHL}
\newcommand{\casehl}[2]{\sbox{\caseHL}{#2}\leavevmode\rlap{\textcolor{#1}{\rule[-.25\baselineskip]{\wd\caseHL}{\baselineskip}}}\usebox{\caseHL}}
\makeatletter
\newcommand{\casehlwords}[2]{\def\casehl@c{#1}\casehl@next#2 \@nil}
\def\casehl@next#1 #2\@nil{\casehl{\casehl@c}{#1}\if\relax\detokenize{#2}\relax\else{\color{\casehl@c}\leaders\vrule height .75\baselineskip depth .25\baselineskip\hskip\fontdimen2\font plus\fontdimen3\font minus\fontdimen4\font}\casehl@next#2\@nil\fi}
\makeatother

\textbf{Normal examination (RadCite, Encoder~1).} \Cref{fig:supp_375} shows the cited region, the complete textual input, the reasoning and the reports. The subject has no positive findings.
\textbf{COVID-19 pneumonia (RadCite, Encoder~1).} \Cref{fig:supp_1292} shows the cited regions, the complete textual input, the reasoning and the reports. The ground-truth positive labels are medical material, atelectasis, lung opacity and consolidation.

\textbf{Vascular calcification and ground-glass opacity (RadCite, Encoder~2).} \Cref{fig:supp_734} shows the cited regions, the complete textual input, the reasoning and the reports. The ground-truth positive labels are arterial wall calcification, coronary artery wall calcification and lung opacity.

\textbf{Calcification, emphysema, nodules and bronchiectasis (RadCite, Encoder~2).} \Cref{fig:supp_1161} shows the cited regions, the complete textual input, the reasoning and the reports. The ground-truth positive labels are arterial wall calcification, coronary artery wall calcification, emphysema, lung nodule and bronchiectasis.

\definecolor{pair375x0}{HTML}{1F77B4}
\definecolor{pair375x1}{HTML}{D62728}
\definecolor{pair375x2}{HTML}{2CA02C}
\definecolor{pair375x3}{HTML}{9467BD}
\definecolor{pair375x4}{HTML}{D35400}
\definecolor{pair375x5}{HTML}{0E7C86}
\definecolor{pair375x6}{HTML}{8C564B}
\definecolor{pair375x7}{HTML}{C2185B}
\definecolor{pair375x8}{HTML}{08519C}
\definecolor{pair375x9}{HTML}{7A7A00}
\definecolor{pair375x10}{HTML}{B8860B}
\definecolor{pair375x11}{HTML}{00897B}
\definecolor{pair375x12}{HTML}{E91E63}
\definecolor{pair375x13}{HTML}{3F51B5}
\definecolor{pair375x14}{HTML}{006D2C}
\begin{figure*}[p]
\centering
\setlength{\fboxsep}{6pt}\setlength{\fboxrule}{1.2pt}\setlength{\topsep}{0pt}\setlength{\partopsep}{0pt}%
\begin{lrbox}{\caseboxA}\begin{minipage}{\dimexpr\textwidth-2\fboxsep-2\fboxrule\relax}
\renewcommand{\ttdefault}{lmtt}\casetextsize
{\centering\includegraphics[width=0.8\linewidth]{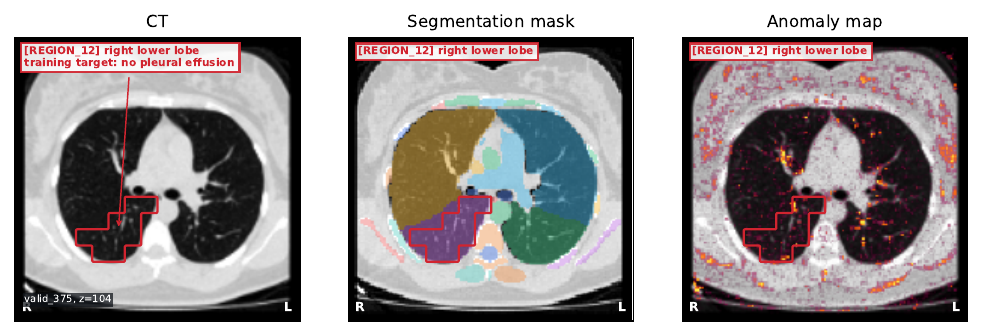}\par}

You are a radiology assistant specialized in chest CT. You are given the CT scan and candidate regions; reason over the regions and write the report.

\par\vspace{2pt}{\fontsize{7}{9}\selectfont\bfseries User Prompt\par}\vspace{2pt}
{\casecodesize\ttfamily\raggedright\frenchspacing\setlength{\parindent}{0pt}\setlength{\parskip}{0pt}%
Regions in this chest CT:\par
[REGION\char95{}0] thyroid gland | anomaly 1.04 | vol 12cm3, core 46mm, hu 49\par
[REGION\char95{}1] left upper lobe | anomaly 0.72 | vol 2cm3, core 18mm, hu -589, emph 5\%, ggo 24\%, dense 6\%, fluid 1\%, sd 291, fluid-vol 0cm3\par
[REGION\char95{}2] left lower lobe | anomaly 0.59 | vol 4cm3, core 24mm, hu -666, emph 9\%, ggo 22\%, dense 5\%, fluid 1\%, sd 279, fluid-vol 0cm3\par
[REGION\char95{}3] right lower lobe | anomaly 0.70 | vol 1cm3, core 22mm, hu -579, emph 1\%, ggo 14\%, dense 10\%, fluid 1\%, sd 276, fluid-vol 0cm3\par
[REGION\char95{}4] right lower lobe | anomaly 0.95 | vol 1cm3, core 16mm, hu -512, emph 3\%, ggo 38\%, dense 11\%, fluid 3\%, sd 291, fluid-vol 0cm3\par
[REGION\char95{}5] costal cartilages | anomaly 0.49 | vol 1cm3, core 30mm, hu -57\par
[REGION\char95{}6] right lower lobe | anomaly 0.62 | vol 2cm3, core 30mm, hu -263, emph 2\%, ggo 27\%, dense 36\%, fluid 5\%, sd 287, fluid-vol 0cm3\par
[REGION\char95{}7] left lower lobe | anomaly 0.58 | vol 2cm3, core 20mm, hu -492, emph 5\%, ggo 27\%, dense 18\%, fluid 4\%, sd 328, fluid-vol 0cm3\par
[REGION\char95{}8] left upper lobe | organ | vol 813cm3, hu -852, emph 4\%, ggo 4\%, dense 1\%, fluid 0\%, sd 131, fluid-vol 1cm3\par
[REGION\char95{}9] left lower lobe | organ | vol 1016cm3, hu -844, emph 3\%, ggo 4\%, dense 1\%, fluid 0\%, sd 142, fluid-vol 2cm3\par
[REGION\char95{}10] right upper lobe | organ | vol 677cm3, hu -853, emph 3\%, ggo 3\%, dense 1\%, fluid 0\%, sd 125, fluid-vol 1cm3\par
[REGION\char95{}11] right middle lobe | organ | vol 299cm3, hu -852, emph 3\%, ggo 4\%, dense 1\%, fluid 0\%, sd 134, fluid-vol 0cm3\par
\casehl{rk2}{[REGION\char95{}12] right lower lobe} | organ | vol 960cm3, hu -844, emph 2\%, ggo 4\%, dense 1\%, fluid 0\%, sd 139, \casehl{rk2}{fluid-vol 2cm3}\par
[REGION\char95{}13] heart | organ | vol 373cm3, hu 30, fluid 33\%, calc 0\%, calc-vol 0.6cm3, fluid-vol 124cm3, ctr 0.41\par
[REGION\char95{}14] aorta | organ | vol 80cm3, hu 20, calc 0\%, calc-vol 0.3cm3\par
[REGION\char95{}15] mediastinal vessels | organ | vol 47cm3, hu 18\par
[REGION\char95{}16] trachea | organ | vol 29cm3, hu -904\par
[REGION\char95{}17] esophagus | organ | vol 16cm3, hu -36\par
Classifier suggests:\par
~~equivocal: lung nodule 0.35\par
~~unlikely: medical material 0.00, arterial wall calcification 0.00, cardiomegaly 0.00 (heart volume / lung volume 0.10, -0.7 SD vs cohort), pericardial effusion 0.02,\par
~~~~coronary artery wall calcification 0.00, hiatal hernia 0.01, lymphadenopathy 0.06, emphysema 0.02, atelectasis 0.00, lung opacity 0.04, pulmonary fibrotic sequela 0.12,\par
~~~~pleural effusion 0.00 (soft-tissue fraction inside the lung mask 0.01, -0.3 SD vs cohort), mosaic attenuation pattern 0.00, peribronchial thickening 0.01, consolidation\par
~~~~0.00, bronchiectasis 0.03, interlobular septal thickening 0.00\par
Cite [REGION\char95{}k] and its numbers for each finding, then write the report.\par
}

\noindent{\color{caserule}\rule{\linewidth}{0.5pt}}

{\fontsize{7}{9}\selectfont\bfseries Decoded Reasoning\par}\vspace{2pt}

{\casecodesize\ttfamily\raggedright\frenchspacing\setlength{\parindent}{0pt}\setlength{\parskip}{0pt}%
REASONING:\par
~~(empty)\par
}
\setlength{\parskip}{2pt}
{\fontsize{7}{9}\selectfont\bfseries Generated Report\par}\vspace{2pt}

FINDINGS: {\color{pair375x0}Trachea, both main bronchi are open.} {\color{pair375x1}Mediastinal main vascular structures, heart contour, size are normal.} {\color{pair375x2}Thoracic aorta diameter is normal.} {\color{pair375x3}Pericardial effusion-thickening was not observed.} {\color{pair375x4}Thoracic esophageal calibration was normal and no significant tumoral wall thickening was detected.} {\color{pair375x5}No enlarged lymph nodes in prevascular, pre-paratracheal, subcarinal or bilateral hilar-axillary pathological dimensions were detected.} {\color{pair375x6}When examined in the lung parenchyma window;} {\color{pair375x7}Aeration of both lung parenchyma is normal and no nodular or infiltrative lesion is detected in the lung parenchyma.} {\color{pair375x8}\casehlwords{rk2}{Pleural effusion-thickening was not detected.}} {\color{pair375x9}Upper abdominal organs included in the sections are normal.} {\color{pair375x10}No space-occupying lesion was detected in the liver that entered the cross-sectional area.} {\color{pair375x11}Bilateral adrenal glands were normal and no space-occupying lesion was detected.} {\color{pair375x12}Bone structures in the study area are natural.} {\color{pair375x13}Vertebral corpus heights are preserved.}

IMPRESSION: {\color{pair375x14}Thoracic CT examination within normal limits}\par

\casedashrule

{\fontsize{7}{9}\selectfont\bfseries Reasoning Target\par}\vspace{2pt}

{\casecodesize\ttfamily\raggedright\frenchspacing\setlength{\parindent}{0pt}\setlength{\parskip}{0pt}%
REASONING:\par
~~\casehl{rk2}{[REGION\char95{}12] right lower lobe} | \casehl{rk2}{fluid-vol 2cm3} -> no Pleural effusion.\par
}

{\fontsize{7}{9}\selectfont\bfseries Ground-truth Report\par}\vspace{2pt}

FINDINGS: {\color{pair375x0}Trachea, both main bronchi are open.} {\color{pair375x1}Mediastinal main vascular structures, heart contour, size are normal.} {\color{pair375x2}Thoracic aorta diameter is normal.} {\color{pair375x3}Pericardial effusion-thickening was not observed.} {\color{pair375x4}Thoracic esophageal calibration was normal and no significant tumoral wall thickening was detected.} {\color{pair375x5}No enlarged lymph nodes in prevascular, pre-paratracheal, subcarinal or bilateral hilar-axillary pathological dimensions were detected.} {\color{pair375x6}When examined in the lung parenchyma window;} {\color{pair375x7}Aeration of both lung parenchyma is normal and no nodular or infiltrative lesion is detected in the lung parenchyma.} {\color{pair375x8}\casehlwords{rk2}{Pleural effusion-thickening was not detected.}} {\color{pair375x9}Upper abdominal organs included in the sections are normal.} {\color{pair375x10}No space-occupying lesion was detected in the liver that entered the cross-sectional area.} {\color{pair375x11}Bilateral adrenal glands were normal and no space-occupying lesion was detected.} {\color{pair375x12}Bone structures in the study area are natural.} {\color{pair375x13}Vertebral corpus heights are preserved.}

IMPRESSION: {\color{pair375x14}Thoracic CT examination within normal limits}\par
\end{minipage}\end{lrbox}%
\fcolorbox{black}{white}{\usebox{\caseboxA}}
\caption{\textbf{A sample scan with no positive labels (RadCite, Encoder~1).} Top: CT, segmentation labels and anomaly detector scores; the red contour marks the cited voxel block of \texttt{REGION\_12} (right lower lobe). Middle: the complete textual input. Bottom: the decoded reasoning and the generated report, followed by the reasoning target and the ground-truth report.}
\label{fig:supp_375}
\end{figure*}

\definecolor{pair1292x0}{HTML}{1F77B4}
\definecolor{pair1292x1}{HTML}{D62728}
\definecolor{pair1292x2}{HTML}{2CA02C}
\definecolor{pair1292x3}{HTML}{9467BD}
\definecolor{pair1292x4}{HTML}{D35400}
\definecolor{pair1292x5}{HTML}{0E7C86}
\definecolor{pair1292x6}{HTML}{08519C}
\definecolor{pair1292x7}{HTML}{8C564B}
\definecolor{pair1292x8}{HTML}{C2185B}
\definecolor{pair1292x9}{HTML}{7A7A00}
\definecolor{pair1292x10}{HTML}{B8860B}
\definecolor{pair1292x11}{HTML}{00897B}
\definecolor{pair1292x12}{HTML}{E91E63}
\definecolor{pair1292x13}{HTML}{006D2C}
\definecolor{pair1292x14}{HTML}{3F51B5}
\begin{figure*}[p]
\centering
\setlength{\fboxsep}{6pt}\setlength{\fboxrule}{1.2pt}\setlength{\topsep}{0pt}\setlength{\partopsep}{0pt}%
\begin{lrbox}{\caseboxA}\begin{minipage}{\dimexpr\textwidth-2\fboxsep-2\fboxrule\relax}
\renewcommand{\ttdefault}{lmtt}\casetextsize
{\centering\includegraphics[width=0.8\linewidth]{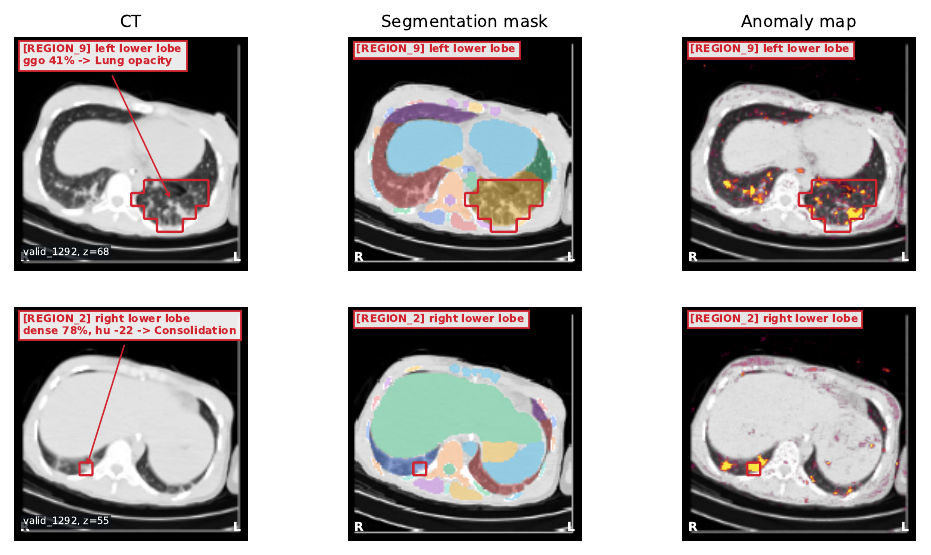}\par}

You are a radiology assistant specialized in chest CT. You are given the CT scan and candidate regions; reason over the regions and write the report.

\par\vspace{2pt}{\fontsize{7}{9}\selectfont\bfseries User Prompt\par}\vspace{2pt}
{\casecodesize\ttfamily\raggedright\frenchspacing\setlength{\parindent}{0pt}\setlength{\parskip}{0pt}%
Regions in this chest CT:\par
[REGION\char95{}0] left lower lobe | anomaly 2.92 | vol 13cm3, core 58mm, hu -108, emph 0\%, ggo 11\%, dense 50\%, fluid 10\%, sd 113, fluid-vol 1cm3\par
[REGION\char95{}1] left upper lobe | anomaly 2.65 | vol 3cm3, core 48mm, hu -71, emph 0\%, ggo 11\%, dense 57\%, fluid 12\%, sd 185, fluid-vol 0cm3\par
\casehl{rk4}{[REGION\char95{}2] right lower lobe} | anomaly 2.50 | vol 2cm3, core 32mm, \casehl{rk4}{hu -22}, emph 0\%, ggo 3\%, \casehl{rk4}{dense 78\%}, fluid 17\%, sd 115, fluid-vol 0cm3\par
[REGION\char95{}3] left upper lobe | anomaly 2.33 | vol 0cm3, core 14mm, hu -152, emph 0\%, ggo 21\%, dense 41\%, fluid 0\%, sd 99, fluid-vol 0cm3\par
[REGION\char95{}4] right lower lobe | anomaly 2.13 | vol 0cm3, core 6mm, hu -180, emph 0\%, ggo 20\%, dense 16\%, fluid 0\%, sd 83, fluid-vol 0cm3\par
\casehl{rk5}{[REGION\char95{}5] left lower lobe} | anomaly 2.22 | vol 0cm3, core 16mm, \casehl{rk5}{hu 4}, emph 0\%, ggo 0\%, \casehl{rk5}{dense 90\%}, fluid 22\%, sd 69, fluid-vol 0cm3\par
[REGION\char95{}6] left upper lobe | anomaly 1.34 | vol 0cm3, core 8mm, hu -127, emph 0\%, ggo 0\%, dense 34\%, fluid 3\%, sd 70, fluid-vol 0cm3\par
[REGION\char95{}7] right lower lobe | anomaly 1.86 | vol 0cm3, core 18mm, hu -79, emph 0\%, ggo 4\%, dense 59\%, fluid 13\%, sd 103, fluid-vol 0cm3\par
[REGION\char95{}8] left upper lobe | organ | vol 513cm3, hu -628, emph 0\%, ggo 20\%, dense 3\%, fluid 0\%, sd 189, fluid-vol 2cm3\par
\casehl{rk5}{[REGION\char95{}9] left lower lobe} | organ | vol 345cm3, hu -451, emph 0\%, \casehl{rk5}{ggo 41\%}, dense 12\%, fluid 2\%, sd 243, fluid-vol 8cm3\par
[REGION\char95{}10] right upper lobe | organ | vol 444cm3, hu -669, emph 0\%, ggo 15\%, dense 2\%, fluid 0\%, sd 155, fluid-vol 1cm3\par
[REGION\char95{}11] right middle lobe | organ | vol 264cm3, hu -680, emph 0\%, ggo 15\%, dense 2\%, fluid 0\%, sd 168, fluid-vol 1cm3\par
[REGION\char95{}12] right lower lobe | organ | vol 453cm3, hu -547, emph 0\%, ggo 36\%, dense 5\%, fluid 1\%, sd 202, fluid-vol 4cm3\par
[REGION\char95{}13] heart | organ | vol 366cm3, hu 42, fluid 17\%, calc 0\%, calc-vol 0.0cm3, fluid-vol 63cm3, ctr 0.51\par
[REGION\char95{}14] aorta | organ | vol 84cm3, hu 45, calc 0\%, calc-vol 0.0cm3\par
[REGION\char95{}15] mediastinal vessels | organ | vol 38cm3, hu 45\par
[REGION\char95{}16] trachea | organ | vol 14cm3, hu -773\par
[REGION\char95{}17] esophagus | organ | vol 14cm3, hu 235\par
Classifier suggests:\par
~~probable: lung opacity 0.92\par
~~likely: medical material 0.63, consolidation 0.69\par
~~equivocal: lymphadenopathy 0.24, bronchiectasis 0.12\par
~~unlikely: arterial wall calcification 0.01, cardiomegaly 0.06 (heart volume / lung volume 0.18, +0.6 SD vs cohort), pericardial effusion 0.04, coronary artery wall\par
~~~~calcification 0.01, hiatal hernia 0.04, emphysema 0.08, atelectasis 0.11, lung nodule 0.15, pulmonary fibrotic sequela 0.09, pleural effusion 0.06 (soft-tissue fraction\par
~~~~inside the lung mask 0.04, +0.5 SD vs cohort), mosaic attenuation pattern 0.01, peribronchial thickening 0.04, interlobular septal thickening 0.16\par
Cite [REGION\char95{}k] and its numbers for each finding, then write the report.\par
}
\end{minipage}\end{lrbox}%
\fcolorbox{black}{white}{\usebox{\caseboxA}}
\caption{\textbf{A sample subject with COVID-19 pneumonia (RadCite, Encoder~1).} Top: CT, segmentation labels and anomaly detector scores; the red contours mark the cited voxel blocks of \texttt{REGION\_9} (left lower lobe) and \texttt{REGION\_2} (right lower lobe). Bottom: the complete textual input. The reasoning and the reports continue on the next page.}

\label{fig:supp_1292}
\end{figure*}

\begin{figure*}[p]
\centering
\setlength{\fboxsep}{6pt}\setlength{\fboxrule}{1.2pt}\setlength{\topsep}{0pt}\setlength{\partopsep}{0pt}%
\begin{lrbox}{\caseboxA}\begin{minipage}{\dimexpr\textwidth-2\fboxsep-2\fboxrule\relax}
\renewcommand{\ttdefault}{lmtt}\casetextsize
{\fontsize{7}{9}\selectfont\bfseries Decoded Reasoning\par}\vspace{2pt}

{\casecodesize\ttfamily\raggedright\frenchspacing\setlength{\parindent}{0pt}\setlength{\parskip}{0pt}%
REASONING:\par
~~\casehl{rk5}{[REGION\char95{}9] left lower lobe} | \casehl{rk5}{ggo 41\%} -> Lung opacity.\par
~~\casehl{rk4}{[REGION\char95{}2] right lower lobe} | \casehl{rk4}{dense 78\%}, \casehl{rk4}{hu -22} -> Consolidation.\par
}
\setlength{\parskip}{2pt}
{\fontsize{7}{9}\selectfont\bfseries Generated Report\par}\vspace{2pt}

FINDINGS: {\color{pair1292x0}Trachea, both main bronchi are open.} {\color{pair1292x1}Mediastinal main vascular structures, heart contour, size are normal.} Thoracic aorta diameter is normal. {\color{pair1292x2}Pericardial effusion-thickening was not observed.} {\color{pair1292x3}Thoracic esophagus calibration was normal and no significant tumoral wall thickening was detected.} {\color{pair1292x4}No enlarged lymph nodes in prevascular, pre-paratracheal, subcarinal or bilateral hilar-axillary pathological dimensions were detected.} {\color{pair1292x5}When examined in the lung parenchyma window;} {\color{pair1292x6}\casehlwords{rk4}{In both lungs, consolidation areas with crazy paving pattern} \casehlwords{rk5}{and accompanying ground glass densities are observed, being more prominent in the lower lobes and peripherally located.}} {\color{pair1292x7}The findings are consistent with the frequently reported imaging features of Covid-19 pneumonia.} {\color{pair1292x8}Upper abdominal organs included in the sections are normal.} {\color{pair1292x9}No space-occupying lesion was detected in the liver that entered the cross-sectional area.} {\color{pair1292x10}Bilateral adrenal glands were normal and no space-occupying lesion was detected.} {\color{pair1292x11}Bone structures in the study area are natural.} {\color{pair1292x12}Vertebral corpus heights are preserved.}

IMPRESSION: {\color{pair1292x13}\casehlwords{rk5}{Typical Covid-19 pneumonia.}} {\color{pair1292x14}It is recommended to be evaluated together with clinical and laboratory findings.}\par

\casedashrule

{\fontsize{7}{9}\selectfont\bfseries Reasoning Target\par}\vspace{2pt}

{\casecodesize\ttfamily\raggedright\frenchspacing\setlength{\parindent}{0pt}\setlength{\parskip}{0pt}%
REASONING:\par
Medical material: present (no region proposal matched).\par
[REGION\char95{}5] left lower lobe | dense 90\%, hu 4 -> Atelectasis.\par
~~\casehl{rk5}{[REGION\char95{}9] left lower lobe} | \casehl{rk5}{ggo 41\%} -> Lung opacity.\par
~~\casehl{rk5}{[REGION\char95{}5] left lower lobe} | \casehl{rk5}{dense 90\%}, \casehl{rk5}{hu 4} -> Consolidation.\par
}

{\fontsize{7}{9}\selectfont\bfseries Ground-truth Report\par}\vspace{2pt}

FINDINGS: Tracheostomy cannula ending 5 cm proximal to the carina was observed. {\color{pair1292x0}Trachea, both main bronchi are open.} No occlusive pathology was observed in the lumen. A nasogastric tube is available. The mediastinum could not be evaluated optimally in the non-contrast examination. {\color{pair1292x1}As far as can be seen; mediastinal main vascular structures, heart contour, size are normal.} {\color{pair1292x2}Pericardial effusion-thickening was not observed.} {\color{pair1292x3}Thoracic esophagus calibration was normal and no significant pathological wall thickening was detected.} {\color{pair1292x4}No enlarged lymph nodes in prevascular, pre-paratracheal, subcarinal or bilateral hilar-axillary pathological dimensions were detected.} {\color{pair1292x5}When examined in the lung parenchyma window;} {\color{pair1292x6}\casehlwords{rk5}{In both lungs, more common central-peripheral crazy paving pattern was observed in the lower lobes, nodular form in the upper lobes, patchy form in the lower lobes,} \casehlwords{rk4}{irregular consolidation areas} \casehlwords{rk5}{with ground glass areas were observed around it.}} \casehlwords{rk4}{Consolidation areas are accompanied by linear atelectasis in the lower lobes.} {\color{pair1292x7}The outlook is consistent with Covid-19 pneumonia.} {\color{pair1292x14}It is recommended to be evaluated together with clinical and laboratory.} {\color{pair1292x8}Upper abdominal organs included in the sections are normal.} {\color{pair1292x9}No space-occupying lesion was detected in the liver that entered the cross-sectional area.} {\color{pair1292x10}Bilateral adrenal glands were normal and no space-occupying lesion was detected.} {\color{pair1292x11}Bone structures in the study area are natural.} {\color{pair1292x12}Vertebral corpus heights are preserved.}

IMPRESSION: {\color{pair1292x13}\casehlwords{rk5}{Findings consistent with Covid-19 pneumonia in the lung parenchyma.}}\par
\end{minipage}\end{lrbox}%
\fcolorbox{black}{white}{\usebox{\caseboxA}}
\addtocounter{figure}{-1}
\caption{\textbf{A sample subject with COVID-19 pneumonia (RadCite, Encoder~1, continued).} The decoded reasoning and the generated report, followed by the reasoning target and the ground-truth report.}
\end{figure*}

\definecolor{pair734x0}{HTML}{1F77B4}
\definecolor{pair734x1}{HTML}{D62728}
\definecolor{pair734x2}{HTML}{2CA02C}
\definecolor{pair734x3}{HTML}{08519C}
\definecolor{pair734x4}{HTML}{9467BD}
\definecolor{pair734x5}{HTML}{D35400}
\definecolor{pair734x6}{HTML}{0E7C86}
\definecolor{pair734x7}{HTML}{006D2C}
\definecolor{pair734x8}{HTML}{8C564B}
\definecolor{pair734x9}{HTML}{C2185B}
\definecolor{pair734x10}{HTML}{7A7A00}
\definecolor{pair734x11}{HTML}{B8860B}
\definecolor{pair734x12}{HTML}{00897B}
\definecolor{pair734x13}{HTML}{E91E63}
\definecolor{pair734x14}{HTML}{54278F}
\begin{figure*}[p]
\centering
\setlength{\fboxsep}{6pt}\setlength{\fboxrule}{1.2pt}\setlength{\topsep}{0pt}\setlength{\partopsep}{0pt}%
\begin{lrbox}{\caseboxA}\begin{minipage}{\dimexpr\textwidth-2\fboxsep-2\fboxrule\relax}
\renewcommand{\ttdefault}{lmtt}\casetextsize
{\centering\includegraphics[width=0.8\linewidth]{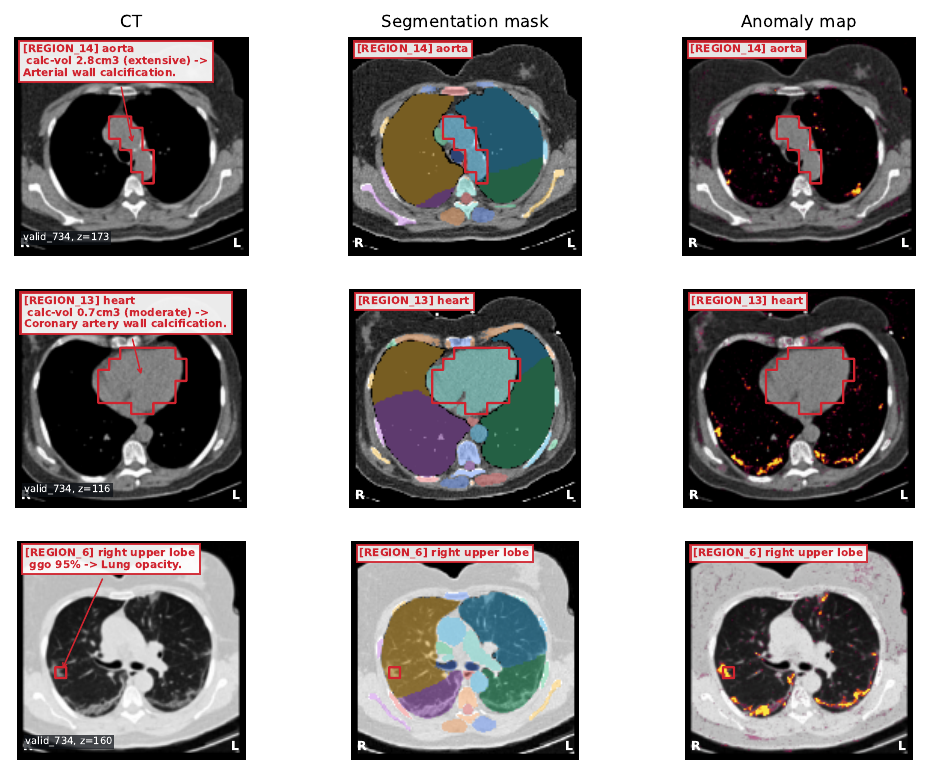}\par}

You are a radiology assistant specialized in chest CT. You are given the CT scan and candidate regions; reason over the regions and write the report.

\par\vspace{2pt}{\fontsize{7}{9}\selectfont\bfseries User Prompt\par}\vspace{2pt}
{\casecodesize\ttfamily\raggedright\frenchspacing\setlength{\parindent}{0pt}\setlength{\parskip}{0pt}%
Regions in this chest CT:\par
[REGION\char95{}0] right lower lobe | anomaly 1.83 | vol 8cm3, core 50mm, hu -321, emph 0\%, ggo 78\%, dense 4\%, fluid 1\%, sd 125, fluid-vol 0cm3\par
[REGION\char95{}1] right upper lobe | anomaly 2.14 | vol 5cm3, core 40mm, hu -322, emph 0\%, ggo 78\%, dense 4\%, fluid 1\%, sd 119, fluid-vol 0cm3\par
[REGION\char95{}2] right lower lobe | anomaly 2.24 | vol 4cm3, core 59mm, hu -243, emph 0\%, ggo 50\%, dense 11\%, fluid 1\%, sd 140, fluid-vol 0cm3\par
[REGION\char95{}3] left upper lobe | anomaly 2.11 | vol 3cm3, core 35mm, hu -314, emph 0\%, ggo 76\%, dense 7\%, fluid 1\%, sd 147, fluid-vol 0cm3\par
[REGION\char95{}4] left lower lobe | anomaly 1.64 | vol 3cm3, core 32mm, hu -327, emph 0\%, ggo 85\%, dense 9\%, fluid 1\%, sd 174, fluid-vol 0cm3\par
[REGION\char95{}5] right lower lobe | anomaly 2.13 | vol 2cm3, core 28mm, hu -219, emph 0\%, ggo 41\%, dense 16\%, fluid 2\%, sd 146, fluid-vol 0cm3\par
\casehl{rk5}{[REGION\char95{}6] right upper lobe} | anomaly 1.51 | vol 1cm3, core 4mm, hu -361, emph 0\%, \casehl{rk5}{ggo 95\%}, dense 1\%, fluid 0\%, sd 74, fluid-vol 0cm3\par
[REGION\char95{}7] right lower lobe | anomaly 1.93 | vol 1cm3, core 9mm, hu -335, emph 0\%, ggo 82\%, dense 3\%, fluid 0\%, sd 103, fluid-vol 0cm3\par
[REGION\char95{}8] left upper lobe | organ | vol 905cm3, hu -810, emph 3\%, ggo 7\%, dense 1\%, fluid 0\%, sd 177, fluid-vol 2cm3\par
[REGION\char95{}9] left lower lobe | organ | vol 909cm3, hu -742, emph 1\%, ggo 16\%, dense 2\%, fluid 0\%, sd 207, fluid-vol 2cm3\par
[REGION\char95{}10] right upper lobe | organ | vol 763cm3, hu -794, emph 1\%, ggo 7\%, dense 1\%, fluid 0\%, sd 172, fluid-vol 1cm3\par
[REGION\char95{}11] right middle lobe | organ | vol 384cm3, hu -845, emph 4\%, ggo 4\%, dense 1\%, fluid 0\%, sd 140, fluid-vol 0cm3\par
[REGION\char95{}12] right lower lobe | organ | vol 842cm3, hu -695, emph 0\%, ggo 21\%, dense 2\%, fluid 0\%, sd 221, fluid-vol 2cm3\par
\casehl{rk3}{[REGION\char95{}13] heart} | organ | vol 464cm3, hu 38, fluid 25\%, calc 0\%, \casehl{rk3}{calc-vol 0.7cm3}, fluid-vol 118cm3, ctr 0.48\par
\casehl{rk1}{[REGION\char95{}14] aorta} | organ | vol 226cm3, hu 42, calc 1\%, \casehl{rk1}{calc-vol 2.8cm3}\par
[REGION\char95{}15] mediastinal vessels | organ | vol 72cm3, hu 39\par
[REGION\char95{}16] trachea | organ | vol 22cm3, hu -857\par
[REGION\char95{}17] esophagus | organ | vol 26cm3, hu -22\par
Classifier suggests:\par
~~probable: lung opacity 0.92\par
~~likely: arterial wall calcification 0.69, coronary artery wall calcification 0.73\par
~~equivocal: hiatal hernia 0.16, lung nodule 0.24, pulmonary fibrotic sequela 0.33, interlobular septal thickening 0.27\par
~~unlikely: medical material 0.02, cardiomegaly 0.03 (heart volume / lung volume 0.12, -0.3 SD vs cohort), pericardial effusion 0.02, lymphadenopathy 0.17, emphysema 0.15,\par
~~~~atelectasis 0.11, pleural effusion 0.00 (soft-tissue fraction inside the lung mask 0.01, -0.3 SD vs cohort), mosaic attenuation pattern 0.01, peribronchial thickening\par
~~~~0.02, consolidation 0.17, bronchiectasis 0.11\par
Cite [REGION\char95{}k] and its numbers for each finding, then write the report.\par
}
\end{minipage}\end{lrbox}%
\fcolorbox{black}{white}{\usebox{\caseboxA}}
\caption{\textbf{A sample subject with vascular calcification and ground-glass opacity (RadCite, Encoder~2).} Top: CT, segmentation labels and anomaly detector scores; the red contours mark the cited voxel blocks of \texttt{REGION\_14} (aorta), \texttt{REGION\_13} (heart) and \texttt{REGION\_6} (right upper lobe). Bottom: the complete textual input. The reasoning and the reports continue on the next page.}

\label{fig:supp_734}
\end{figure*}

\begin{figure*}[p]
\centering
\setlength{\fboxsep}{6pt}\setlength{\fboxrule}{1.2pt}\setlength{\topsep}{0pt}\setlength{\partopsep}{0pt}%
\begin{lrbox}{\caseboxA}\begin{minipage}{\dimexpr\textwidth-2\fboxsep-2\fboxrule\relax}
\renewcommand{\ttdefault}{lmtt}\casetextsize
{\fontsize{7}{9}\selectfont\bfseries Decoded Reasoning\par}\vspace{2pt}

{\casecodesize\ttfamily\raggedright\frenchspacing\setlength{\parindent}{0pt}\setlength{\parskip}{0pt}%
REASONING:\par
~~\casehl{rk1}{[REGION\char95{}14] aorta} | \casehl{rk1}{calc-vol 2.8cm3} (extensive) -> Arterial wall calcification.\par
~~\casehl{rk3}{[REGION\char95{}13] heart} | \casehl{rk3}{calc-vol 0.7cm3} (moderate) -> Coronary artery wall calcification.\par
~~\casehl{rk5}{[REGION\char95{}6] right upper lobe} | \casehl{rk5}{ggo 95\%} -> Lung opacity.\par
}
\setlength{\parskip}{2pt}
{\fontsize{7}{9}\selectfont\bfseries Generated Report\par}\vspace{2pt}

FINDINGS: {\color{pair734x0}Trachea, both main bronchi are open.} {\color{pair734x1}Mediastinal main vascular structures, heart contour, size are normal.} Thoracic aorta diameter is normal. {\color{pair734x2}Pericardial effusion-thickening was not observed.} {\color{pair734x3}\casehlwords{rk1}{Calcific atheroma plaques are observed in the aortic arch} \casehlwords{rk3}{and coronary arteries.}} {\color{pair734x4}Thoracic esophagus calibration was normal and no significant tumoral wall thickening was detected.} {\color{pair734x5}No enlarged lymph nodes in prevascular, pre-paratracheal, subcarinal or bilateral hilar-axillary pathological dimensions were detected.} {\color{pair734x6}When examined in the lung parenchyma window;} {\color{pair734x7}\casehlwords{rk5}{Diffuse peripherally located patchy ground glass densities are observed in both lungs.}} {\color{pair734x8}The findings were evaluated in favor of Covid-19 viral pneumonia.} Clinical laboratory correlation monitoring is recommended. {\color{pair734x9}Upper abdominal organs included in the sections are normal.} {\color{pair734x10}No space-occupying lesion was detected in the liver that entered the cross-sectional area.} {\color{pair734x11}Bilateral adrenal glands were normal and no space-occupying lesion was detected.} {\color{pair734x12}Bone structures in the study area are natural.} {\color{pair734x13}Vertebral corpus heights are preserved.}

IMPRESSION: {\color{pair734x14}\casehlwords{rk5}{Findings consistent with Covid-19 viral pneumonia.}} Clinical laboratory correlation is recommended. {\color{pair734x3}\casehlwords{rk1}{Calcific atheroma plaques in the aortic arch} \casehlwords{rk3}{and coronary arteries.}}\par

\casedashrule

{\fontsize{7}{9}\selectfont\bfseries Reasoning Target\par}\vspace{2pt}

{\casecodesize\ttfamily\raggedright\frenchspacing\setlength{\parindent}{0pt}\setlength{\parskip}{0pt}%
REASONING:\par
~~\casehl{rk1}{[REGION\char95{}14] aorta} | \casehl{rk1}{calc-vol 2.8cm3} (extensive) -> Arterial wall calcification.\par
~~\casehl{rk3}{[REGION\char95{}13] heart} | \casehl{rk3}{calc-vol 0.7cm3} (moderate) -> Coronary artery wall calcification.\par
~~\casehl{rk5}{[REGION\char95{}6] right upper lobe} | \casehl{rk5}{ggo 95\%} -> Lung opacity.\par
}

{\fontsize{7}{9}\selectfont\bfseries Ground-truth Report\par}\vspace{2pt}

FINDINGS: {\color{pair734x0}Trachea, both main bronchi are open.} {\color{pair734x1}Mediastinal main vascular structures, heart contour, size are normal.} {\color{pair734x2}Pericardial effusion-thickening was not observed.} {\color{pair734x4}Thoracic esophagus calibration was normal and no significant pathological wall thickening was detected.} {\color{pair734x3}\casehlwords{rk1}{Calcific atheroma plaques are observed in the aorta} \casehlwords{rk3}{and coronary arteries.}} {\color{pair734x5}No enlarged lymph nodes in prevascular, pre-paratracheal, subcarinal or bilateral hilar-axillary pathological dimensions were detected.} {\color{pair734x6}When examined in the lung parenchyma window;} {\color{pair734x7}\casehlwords{rk5}{there are common patchy ground glass densities in both lungs.}} {\color{pair734x8}The outlook is in favor of viral pneumonia.} {\color{pair734x9}Upper abdominal organs included in the sections are normal.} {\color{pair734x10}No space-occupying lesion was detected in the liver that entered the cross-sectional area.} {\color{pair734x11}Bilateral adrenal glands were normal and no space-occupying lesion was detected.} {\color{pair734x12}Bone structures in the study area are natural.} {\color{pair734x13}Vertebral corpus heights are preserved.}

IMPRESSION: {\color{pair734x14}\casehlwords{rk5}{Typical-probable Covid-19 pneumonia.}}\par
\end{minipage}\end{lrbox}%
\fcolorbox{black}{white}{\usebox{\caseboxA}}
\addtocounter{figure}{-1}
\caption{\textbf{A sample subject with vascular calcification and ground-glass opacity (RadCite, Encoder~2, continued).} The decoded reasoning and the generated report, followed by the reasoning target and the ground-truth report.}
\end{figure*}

\definecolor{pair1161x0}{HTML}{1F77B4}
\definecolor{pair1161x1}{HTML}{D62728}
\definecolor{pair1161x2}{HTML}{08519C}
\definecolor{pair1161x3}{HTML}{006D2C}
\definecolor{pair1161x4}{HTML}{54278F}
\definecolor{pair1161x5}{HTML}{2CA02C}
\definecolor{pair1161x6}{HTML}{9467BD}
\definecolor{pair1161x7}{HTML}{D35400}
\definecolor{pair1161x8}{HTML}{0E7C86}
\definecolor{pair1161x9}{HTML}{8C564B}
\definecolor{pair1161x10}{HTML}{7A0177}
\definecolor{pair1161x11}{HTML}{C2185B}
\definecolor{pair1161x12}{HTML}{7A7A00}
\definecolor{pair1161x13}{HTML}{B8860B}
\definecolor{pair1161x14}{HTML}{00897B}
\definecolor{pair1161x15}{HTML}{E91E63}
\definecolor{pair1161x16}{HTML}{A63603}
\definecolor{pair1161x17}{HTML}{4D4D4D}
\begin{figure*}[p]
\centering
\setlength{\fboxsep}{6pt}\setlength{\fboxrule}{1.2pt}\setlength{\topsep}{0pt}\setlength{\partopsep}{0pt}%
\begin{lrbox}{\caseboxA}\begin{minipage}{\dimexpr\textwidth-2\fboxsep-2\fboxrule\relax}
\renewcommand{\ttdefault}{lmtt}\casetextsize
{\centering\includegraphics[width=0.88\linewidth]{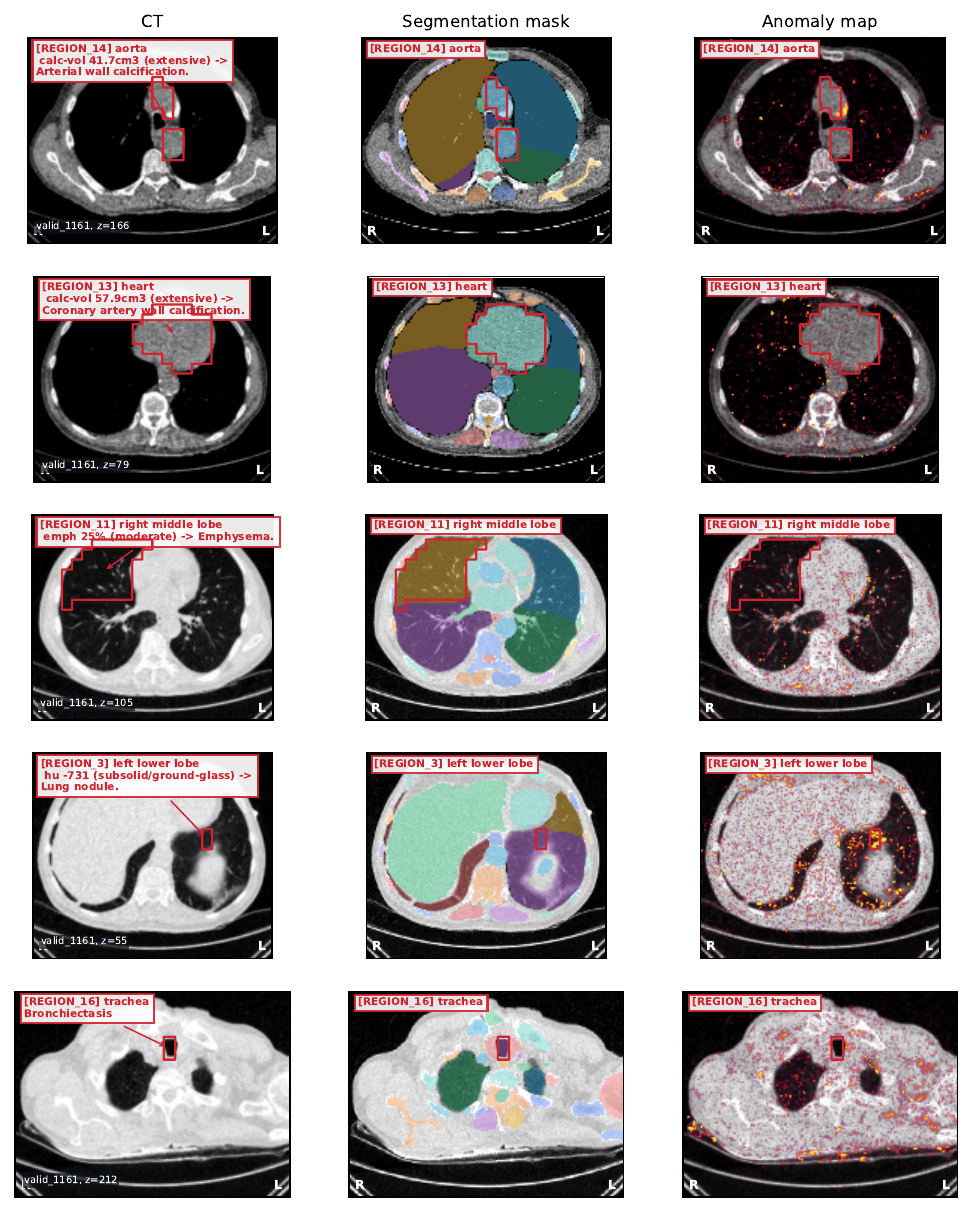}\par}
\end{minipage}\end{lrbox}%
\fcolorbox{black}{white}{\usebox{\caseboxA}}
\caption{\textbf{A sample subject with five positive labels (RadCite, Encoder~2).} CT, segmentation labels and anomaly detector scores; the red contours mark the cited voxel blocks of \texttt{REGION\_14} (aorta), \texttt{REGION\_13} (heart), \texttt{REGION\_11} (right middle lobe), \texttt{REGION\_3} (left lower lobe) and \texttt{REGION\_16} (trachea). The textual input, the reasoning and the reports continue on the next page.}
\label{fig:supp_1161}
\end{figure*}

\begin{figure*}[p]
\centering
\setlength{\fboxsep}{6pt}\setlength{\fboxrule}{1.2pt}\setlength{\topsep}{0pt}\setlength{\partopsep}{0pt}%
\begin{lrbox}{\caseboxA}\begin{minipage}{\dimexpr\textwidth-2\fboxsep-2\fboxrule\relax}
\renewcommand{\ttdefault}{lmtt}\casetextsize
You are a radiology assistant specialized in chest CT. You are given the CT scan and candidate regions; reason over the regions and write the report.

\par\vspace{2pt}{\fontsize{7}{9}\selectfont\bfseries User Prompt\par}\vspace{2pt}
{\casecodesize\ttfamily\raggedright\frenchspacing\setlength{\parindent}{0pt}\setlength{\parskip}{0pt}%
Regions in this chest CT:\par
[REGION\char95{}0] aorta | anomaly 0.76 | vol 3cm3, core 46mm, hu 269, calc 54\%, calc-vol 1.5cm3\par
[REGION\char95{}1] left lower lobe | anomaly 0.60 | vol 5cm3, core 69mm, hu -105, emph 0\%, ggo 4\%, dense 50\%, fluid 6\%, sd 111, fluid-vol 0cm3\par
[REGION\char95{}2] costal cartilages | anomaly 0.58 | vol 3cm3, core 45mm, hu -73\par
\casehl{rk4}{[REGION\char95{}3] left lower lobe} | anomaly 0.87 | vol 2cm3, core 34mm, \casehl{rk4}{hu -731}, emph 5\%, ggo 12\%, dense 4\%, fluid 0\%, sd 238, fluid-vol 0cm3\par
[REGION\char95{}4] costal cartilages | anomaly 0.76 | vol 2cm3, core 46mm, hu -105\par
[REGION\char95{}5] liver | anomaly 0.74 | vol 2cm3, core 54mm, hu -90\par
[REGION\char95{}6] left lower lobe | anomaly 0.67 | vol 2cm3, core 29mm, hu -620, emph 10\%, ggo 8\%, dense 16\%, fluid 2\%, sd 359, fluid-vol 0cm3\par
[REGION\char95{}7] unlabeled | anomaly 0.49 | vol 1cm3, core 34mm, hu -89\par
[REGION\char95{}8] left upper lobe | organ | vol 1717cm3, hu -873, emph 20\%, ggo 3\%, dense 1\%, fluid 0\%, sd 145, fluid-vol 2cm3\par
[REGION\char95{}9] left lower lobe | organ | vol 1319cm3, hu -845, emph 17\%, ggo 4\%, dense 2\%, fluid 0\%, sd 176, fluid-vol 3cm3\par
[REGION\char95{}10] right upper lobe | organ | vol 1521cm3, hu -868, emph 18\%, ggo 3\%, dense 1\%, fluid 0\%, sd 149, fluid-vol 2cm3\par
\casehl{rk5}{[REGION\char95{}11] right middle lobe} | organ | vol 714cm3, hu -886, \casehl{rk5}{emph 25\%}, ggo 2\%, dense 1\%, fluid 0\%, sd 138, fluid-vol 1cm3\par
[REGION\char95{}12] right lower lobe | organ | vol 1505cm3, hu -850, emph 17\%, ggo 4\%, dense 1\%, fluid 0\%, sd 167, fluid-vol 4cm3\par
\casehl{rk3}{[REGION\char95{}13] heart} | organ | vol 726cm3, hu 32, fluid 17\%, calc 8\%, \casehl{rk3}{calc-vol 57.9cm3}, fluid-vol 122cm3, ctr 0.42\par
\casehl{rk1}{[REGION\char95{}14] aorta} | organ | vol 386cm3, hu 46, calc 11\%, \casehl{rk1}{calc-vol 41.7cm3}\par
[REGION\char95{}15] mediastinal vessels | organ | vol 113cm3, hu 23\par
\casehl{rk2}{[REGION\char95{}16] trachea} | organ | vol 45cm3, hu -866\par
[REGION\char95{}17] esophagus | organ | vol 41cm3, hu 6\par
Classifier suggests:\par
~~probable: arterial wall calcification 1.00, coronary artery wall calcification 1.00, emphysema 0.92, lung nodule 0.80\par
~~likely: hiatal hernia 0.23, lymphadenopathy 0.44, atelectasis 0.45, pulmonary fibrotic sequela 0.60, peribronchial thickening 0.26, bronchiectasis 0.37\par
~~equivocal: lung opacity 0.28\par
~~unlikely: medical material 0.16, cardiomegaly 0.03 (heart volume / lung volume 0.11, -0.6 SD vs cohort), pericardial effusion 0.02, pleural effusion 0.01 (soft-tissue\par
~~~~fraction inside the lung mask 0.01, -0.3 SD vs cohort), mosaic attenuation pattern 0.03, consolidation 0.06, interlobular septal thickening 0.09\par
Cite [REGION\char95{}k] and its numbers for each finding, then write the report.\par
}

\noindent{\color{caserule}\rule{\linewidth}{0.5pt}}

{\fontsize{7}{9}\selectfont\bfseries Decoded Reasoning\par}\vspace{2pt}

{\casecodesize\ttfamily\raggedright\frenchspacing\setlength{\parindent}{0pt}\setlength{\parskip}{0pt}%
REASONING:\par
~~\casehl{rk1}{[REGION\char95{}14] aorta} | \casehl{rk1}{calc-vol 41.7cm3} (extensive) -> Arterial wall calcification.\par
~~\casehl{rk3}{[REGION\char95{}13] heart} | \casehl{rk3}{calc-vol 57.9cm3} (extensive) -> Coronary artery wall calcification.\par
~~\casehl{rk5}{[REGION\char95{}11] right middle lobe} | \casehl{rk5}{emph 25\%} (moderate) -> Emphysema.\par
~~\casehl{rk4}{[REGION\char95{}3] left lower lobe} | \casehl{rk4}{hu -731} (subsolid/ground-glass) -> Lung nodule.\par
~~\casehl{rk2}{[REGION\char95{}16] trachea} -> Bronchiectasis.\par
}
\setlength{\parskip}{2pt}
{\fontsize{7}{9}\selectfont\bfseries Generated Report\par}\vspace{2pt}

FINDINGS: {\color{pair1161x0}Trachea and both main bronchi are open.} {\color{pair1161x1}No occlusive pathology was detected in the trachea and both main bronchi.} {\color{pair1161x2}\casehlwords{rk2}{There is minimal bronchiectasis in the central parts of both lungs.}} {\color{pair1161x3}\casehlwords{rk5}{There are emphysematous changes in both lungs.}} {\color{pair1161x4}\casehlwords{rk4}{There are millimetric nonspecific nodules in both lungs.}} {\color{pair1161x5}No mass or infiltrative lesion was detected in both lungs.} {\color{pair1161x6}Mediastinal structures cannot be evaluated optimally because contrast material is not given.} {\color{pair1161x7}As far as can be observed: Heart contour and size are normal.} {\color{pair1161x8}No pleural or pericardial effusion was detected.} {\color{pair1161x9}The widths of the mediastinal main vascular structures are normal.} {\color{pair1161x10}\casehlwords{rk1}{There are atheromatous plaques in the aorta} \casehlwords{rk3}{and coronary arteries.}} {\color{pair1161x11}No pathologically enlarged lymph nodes were detected in the mediastinum and hilar regions.} {\color{pair1161x12}No pathological wall thickness increase was observed in the esophagus within the sections.} {\color{pair1161x13}No upper abdominal free fluid-collection was detected in the sections.} {\color{pair1161x14}No enlarged lymph nodes in pathological dimensions were detected.} In the upper abdominal organs within the sections, there is no mass with distinguishable borders as far as it can be observed within the borders of non-enhanced CT. Thoracic vertebral corpus heights, alignments and densities are normal. Intervertebral disc distances are preserved. The neural foramina are open. {\color{pair1161x15}No lytic-destructive lesions were detected in the bone structures within the sections.}

IMPRESSION: {\color{pair1161x3}\casehlwords{rk5}{Emphysematous changes in both lungs .}} {\color{pair1161x16}\casehlwords{rk4}{Millimetric nodules in both lungs.}} {\color{pair1161x17}\casehlwords{rk1}{Atherosclerotic changes in the aorta} \casehlwords{rk3}{and coronary arteries.}}\par

\casedashrule

{\fontsize{7}{9}\selectfont\bfseries Reasoning Target\par}\vspace{2pt}

{\casecodesize\ttfamily\raggedright\frenchspacing\setlength{\parindent}{0pt}\setlength{\parskip}{0pt}%
REASONING:\par
~~\casehl{rk1}{[REGION\char95{}14] aorta} | \casehl{rk1}{calc-vol 41.7cm3} (extensive) -> Arterial wall calcification.\par
~~\casehl{rk3}{[REGION\char95{}13] heart} | \casehl{rk3}{calc-vol 57.9cm3} (extensive) -> Coronary artery wall calcification.\par
~~\casehl{rk5}{[REGION\char95{}11] right middle lobe} | \casehl{rk5}{emph 25\%} (moderate) -> Emphysema.\par
~~\casehl{rk4}{[REGION\char95{}3] left lower lobe} | \casehl{rk4}{hu -731} (subsolid/ground-glass) -> Lung nodule.\par
~~\casehl{rk2}{[REGION\char95{}16] trachea} -> Bronchiectasis.\par
}

{\fontsize{7}{9}\selectfont\bfseries Ground-truth Report\par}\vspace{2pt}

FINDINGS: {\color{pair1161x0}Trachea and both main bronchi are open.} {\color{pair1161x1}No occlusive pathology was detected in the trachea and both main bronchi.} {\color{pair1161x2}\casehlwords{rk2}{There is minimal bronchiectasis in the central parts of both lungs.}} {\color{pair1161x3}\casehlwords{rk5}{Emphysematous changes are observed in both lungs.}} {\color{pair1161x4}\casehlwords{rk4}{There are millimetric nonspecific nodules in both lungs.}} {\color{pair1161x5}No mass or infiltrative lesion was detected in both lungs.} {\color{pair1161x6}Mediastinal structures cannot be evaluated optimally because contrast material is not given.} {\color{pair1161x7}As far as can be observed: Heart contour and size are normal.} {\color{pair1161x8}There is no pleural or pericardial effusion.} {\color{pair1161x10}\casehlwords{rk1}{There are atheromatous plaques in the aorta} \casehlwords{rk3}{and coronary arteries.}} {\color{pair1161x9}The widths of the mediastinal main vascular structures are normal.} {\color{pair1161x11}No pathologically enlarged lymph nodes were detected in the mediastinum and hilar regions.} {\color{pair1161x12}No pathological wall thickness increase was observed in the esophagus within the sections.} {\color{pair1161x13}No upper abdominal free fluid-collection was observed in the sections.} {\color{pair1161x14}No enlarged lymph nodes in pathological dimensions were detected.} There are millimetric stones in both kidneys. {\color{pair1161x15}No lytic-destructive lesions were detected in the bone structures within the sections.}

IMPRESSION: {\color{pair1161x2}\casehlwords{rk2}{Minimal bronchiectasis in the central segments of both lungs.}} {\color{pair1161x16}\casehlwords{rk4}{Millimetric nodules in both lungs.}}  {\color{pair1161x17}\casehlwords{rk1}{Atherosclerotic changes in the aorta} \casehlwords{rk3}{and coronary arteries.}} Bilateral nephrolithiasis.\par
\end{minipage}\end{lrbox}%
\fcolorbox{black}{white}{\usebox{\caseboxA}}
\addtocounter{figure}{-1}
\caption{\textbf{A sample subject with five positive labels (RadCite, Encoder~2, continued).} Top: the complete textual input. Bottom: the decoded reasoning and the generated report, followed by the reasoning target and the ground-truth report.}
\end{figure*}

\section{Licenses and Code Availability}
\label{supp:ethics}

CT-RATE v2 \cite{hamamci_generalist_2026} is released under the CC BY-NC-SA 4.0 license. %
Both encoders are used with their publicly released weights. Encoder~1 is COLIPRI-CRM \cite{wald_comprehensive_2026}, released under the MIT license, and Encoder~2 is the CT-ViT image encoder of CT-CLIP \cite{hamamci_generalist_2026}, released under the CC BY-NC-SA 4.0 license. Segmentation uses TotalSegmentator v2.12.0 \cite{wasserthal_totalsegmentator_2023}, and the decoder is Qwen3-8B \cite{yang_qwen3_2025}, both released under the Apache 2.0 license. 

We have described the method in detail to enable researchers to reproduce it using publicly available components. However, due to institutional policy restrictions, we are unable to publicly release the code, model weights or the data derived from it. Access can be provided through collaboration agreements, subject to institutional and regulatory approval. A prototype is being developed for future release.

\section{Ethics Statement}
\label{supp:use}

This work uses only CT-RATE v2 \cite{hamamci_generalist_2026}, a public dataset of de-identified chest CT volumes with radiology reports. No additional patient data or human annotations were collected, so no additional ethics approval was required. 

RadCite is a research system. It is not a medical device and has not been clinically validated. Its citations are designed to make the generated findings verifiable by a radiologist, not to replace the radiologist's reading.

\end{document}